\PassOptionsToPackage{dvipsnames}{xcolor}
\documentclass{article} 
\usepackage{iclr2027_conference, times}

\usepackage[utf8]{inputenc} 
\usepackage[T1]{fontenc}    
\usepackage{hyperref}       
\usepackage{url}            
\usepackage{microtype}      
\usepackage[dvipsnames]{xcolor} 
\usepackage{graphicx}       
\usepackage{amsmath, amssymb, amsthm}
\usepackage{mathtools}
\usepackage{bm}
\usepackage{booktabs}
\usepackage{longdivision}
\newcommand{\Ns}{N_s} 
\newcommand{\Nx}{N_x}
\newcommand{\Ny}{N_y}
\newcommand{\R}{\mathbb{R}} 
\newcommand{\E}{\mathbb{E}}
\newcommand{\tr}{\operatorname{tr}}
\newcommand{\col}{\operatorname{col}}
\newcommand{\diag}{\operatorname{diag}}

\newcommand{\sv}{\bm{s}} 
\newcommand{\xv}{\bm{x}}
\newcommand{\yv}{\bm{y}}

\newcommand{\norm}[1]{\left\|#1\right\|} 

\newcommand{\Frob}[1]{\left\|#1\right\|_F}
\newcommand{\avg}[1]{\langle #1 \rangle}

\newcommand\note[1]{\textcolor{RoyalBlue}{[#1]}}

\theoremstyle{plain}
\newtheorem{lemma}{Lemma}
\newtheorem{proposition}{Proposition}

\hypersetup{
    hidelinks
}

\title{\Large Data Selection for Continual Learning: \\
\large A Theoretical Analysis of Sample Scoring under Task Similarity}

\author{%
  \normalfont
  \fontsize{9}{10}\selectfont
  \begin{tabular}[t]{@{}l@{\hspace{1.5em}}l@{}}
        \textbf{CiCi Xingyu Zheng} & \textbf{Zihan Zhang} \\
    Studio D3 & Neural Dynamics \\
    Allen Institute & Allen Institute \\  \texttt{cici.zheng@alleninstitute.org} & \texttt{zihan.zhang@alleninstitute.org} \\[0.3em]
    \textbf{Ziyan Li} & \textbf{Stefan Mihalas} \\
    Department of Physics & Neural Dynamics \\
    Washington University in St. Louis & Allen Institute \\
    \texttt{li.ziyan@wustl.edu} & \texttt{stefanm@alleninstitute.org} \\[0.3em]
    \textbf{Naoki Hiratani} & \\
    Department of Neuroscience & \\
    Washington University in St. Louis & \\
    \texttt{hiratani@wustl.edu} &
  \end{tabular}%
}
\iclrfinalcopy 

\begin{document}

\maketitle

\begin{abstract}
Data selection is a promising method for data-efficient learning. Previous theory of data selection has revealed algorithms and their efficiency under a stationary learning objective, yet it remains unclear how systems select data in the presence of distributional shift.
We analytically study the learning performance of score-based data selection methods in a structured linear teacher–student model with a two-task continual learning setting. By analyzing the latent covariance under sample reweighting and hard sample selection, we relate each score's performance relative to uniform sampling to feature and readout similarity between tasks.
We examine two representative scoring rules based on feature novelty and residual error. Selection based on feature novelty consistently improves the trade-off between learning the new task and retaining the old one, whereas the performance of residual-based selection depends on the relationship between the tasks: high-error samples help when the old and the new tasks are sufficiently aligned but increase forgetting when the outputs are not aligned between the tasks. 
Experiments on CIFAR-100, CUB-200, and AwA2 qualitatively support the predicted dependence on task similarity and show that hard selection can produce larger retention effects than reweighting, and nonlinear CIFAR-100 experiments show a similar score ordering.
Together, these findings suggest that task relationships can guide the selection of training examples in sequential learning.
\end{abstract}

\section{Introduction}
Continual learning requires a model to acquire new tasks without erasing what it has already learned. Most approaches address this stability-plasticity problem by controlling \textit{how} the model is updated, for example by penalizing movement of important parameters~\citep{kirkpatrick2017overcoming,zenke2017continual} or by restricting updates to directions that interfere less with previous tasks~\citep{farajtabar2020orthogonal,saha2021gradient}. A complementary question is which \textit{data samples} the model should prioritize while learning a new task.

Data selection is well studied in single-task learning, where examples can differ substantially in their contribution to training~\citep{paul2021deep,sorscher2022beyond}. 
In continual learning, selecting which incoming examples to train on or label can also help balance new-task learning and retention~\citep{yoon2021online,park2025active}. However, the benefits depend on how selection is combined with continual learning: some combinations improve adaptation to the current task while increasing forgetting~\citep{yildirim2026coresets}. An example's value therefore depends on both the current task and what the model has already learned. How the relationship between tasks shapes this trade-off remains less understood.

We study this interaction in a two-task teacher-student model, making task relationships explicit and analytically tractable~\citep{lee2021continual,evron2022catastrophic,hiratani2024disentangling}. Linear models have provided insights into how task similarity, task order, and regularization affect transfer and forgetting~\citep{evron2022catastrophic, lin2023theory, li2025optimal}. Building on those linear frameworks, we introduce a structured latent representation and vary regularization strength to control the trade-off between learning and retention (Section~\ref{sec:setup}). This allows us to analyze how prioritizing certain task-2 examples affects task-1 retention and task-2 acquisition. 

We examine two scoring rules that capture different notions of sample value (Section~\ref{sec:setup}). \textit{Feature novelty} favors examples whose inputs have larger components orthogonal to the previous task’s feature subspace, while \textit{residual error} favors examples that the current model predicts poorly, closely related to hardness-based data selection~\citep{paul2021deep}. We first analyze score-proportional reweighting of data samples to characterize how each score changes the extent of learning along shared and task-specific directions under a constraint on weight changes. This yields a criterion for task-1 retention after task-2 learning: at matched task-2 performance, data selection helps the retention when it leads the model to learn proportionally more along task-2-specific directions than along shared directions (Section~\ref{sec:reweighting}).

The two scores lead to different outcomes. We show, in an analytically tractable reweighting setting, that feature-novelty-based scoring improves the stability-plasticity trade-off, whereas the performance of residual-error-based scoring depends on task similarity. When tasks share features but disagree in their outputs, prioritizing high-error samples increases forgetting; when tasks are sufficiently aligned, it improves retention relative to uniform sampling. Feature overlap and readout similarity define the boundary between these regimes (Section~\ref{sec:reweighting}).

We further show that the same qualitative conclusions extend to hard budgeted selection of training examples, and use a Gaussian approximation to predict how the size of each effect varies with the retained fraction (Section~\ref{sec:hard-selection}). This connects the reweighting analysis to the practical setting of retaining a fixed fraction of the highest-scoring training examples~\citep{sorscher2022beyond}.
Experiments with pretrained features on CIFAR-100, CUB-200, and AwA2 qualitatively support the predicted dependence on task similarity, including changes in the sign of the residual retention gap (Sections~\ref{sec:exp1} and~\ref{sec:exp23}).
Moreover, five-task simulations support the dependence of scoring-rule performance on task alignment beyond the two-task setting (Appendix~\ref{app:five-task}), and five-task linear CIFAR-100 experiments recover the same retention trends among scoring rules when tasks share features but disagree in their outputs (Appendix~\ref{app:exp1-five-task}).
Last but not least, nonlinear readout experiments with frozen features and end-to-end CIFAR-100 experiments with evolving representations also recover the conflict-regime retention ordering (Appendix~\ref{app:exp1-nonlinear} and~\ref{app:exp1-e2e}).

\section{Related Work}
\textbf{Continual learning theory. \: } Analytically tractable models have been widely used to study transfer and forgetting in continual learning, including nonlinear teacher-student and statistical-mechanical analyses~\citep{saad1995exact,asanuma2021statistical,lee2021continual,mori2025optimal,shan2026order}, and continual linear regression models~\citep{evron2022catastrophic,lin2023theory,goldfarb2024joint, hiratani2024disentangling}. Prior work has clarified how task similarity, including similarity in feature representations and readouts, shapes transfer and interference between sequentially learned tasks~\citep{lee2021continual,goldfarb2023analysis,hiratani2024disentangling}. We build on this framework but shift the focus from overall learning dynamics to sample-level reweighting.

\textbf{Data selection in single-task learning.\;}
Early work showed that actively querying informative examples can improve sample efficiency~\citep{seung1992query}. Sample efficiency also motivates subsequent work on active learning and coreset formation~\citep{sener2017active,mirzasoleiman2020coresets}. Modern data-selection methods similarly ask which examples from an available training set should be emphasized or retained. Some selection rules prioritize difficult or informative examples using loss, gradient norm, or forgetting events~\citep{katharopoulos2018not,toneva2018empirical,paul2021deep}, while others emphasize coverage in feature space or gradient space~\citep{mirzasoleiman2020coresets,killamsetty2021grad}. Theory has shown that difficulty-based pruning can improve data efficiency~\citep{sorscher2022beyond}. Theory-informed methods also use prediction error to guide selection as the model evolves~\citep{gurbuz2025peaks}. These studies largely consider sample value within a single task objective.

\textbf{Data selection in continual learning. \;}
In continual learning, sample selection has been studied most extensively in experience replay. Past examples are selected using criteria such as gradient interference~\citep{aljundi2019gradient}, approximation of class feature statistics~\citep{rebuffi2017icarl}, or their contribution to stability and plasticity~\citep{sun2022exploring}. Theory has further examined how replay should depend on task similarity~\citep{mori2025optimal}. 
Active continual learning instead asks which incoming examples should be labeled under a limited annotation budget, using criteria such as predictive uncertainty and diversity~\citep{vu2024active}, feature reconstruction errors relative to old and new class subspaces~\citep{rios2024cual}, or Fisher information accounting for past and current tasks~\citep{park2025active}.
Selection of current-task training data has also been evaluated empirically across continual-learning methods~\citep{yildirim2026coresets}. Online coreset selection~\citep{yoon2021online} combines selection with replay, training on and storing only current-task samples whose gradients are aligned with those of the replay buffer.
Another related work on fine-tuning shows that upweighting examples with low pretrained-model loss can reduce forgetting of the pretraining task~\citep{sanyal2025upweighting}. Among these studies, the feature reconstruction criterion of \citet{rios2024cual} is closely related to our feature-novelty score, while the pretrained-model loss used by \citet{sanyal2025upweighting} corresponds to our residual-error score, although their weighting favors low-error examples. These studies demonstrate the potential benefits of sample scoring in continual learning, but how their effects depend on the relationship between tasks remains less understood.

\section{Set-up}
\label{sec:setup}
\begin{figure}[h!]
    \centering
    \vspace{-.8cm}
    \includegraphics[width=\textwidth]{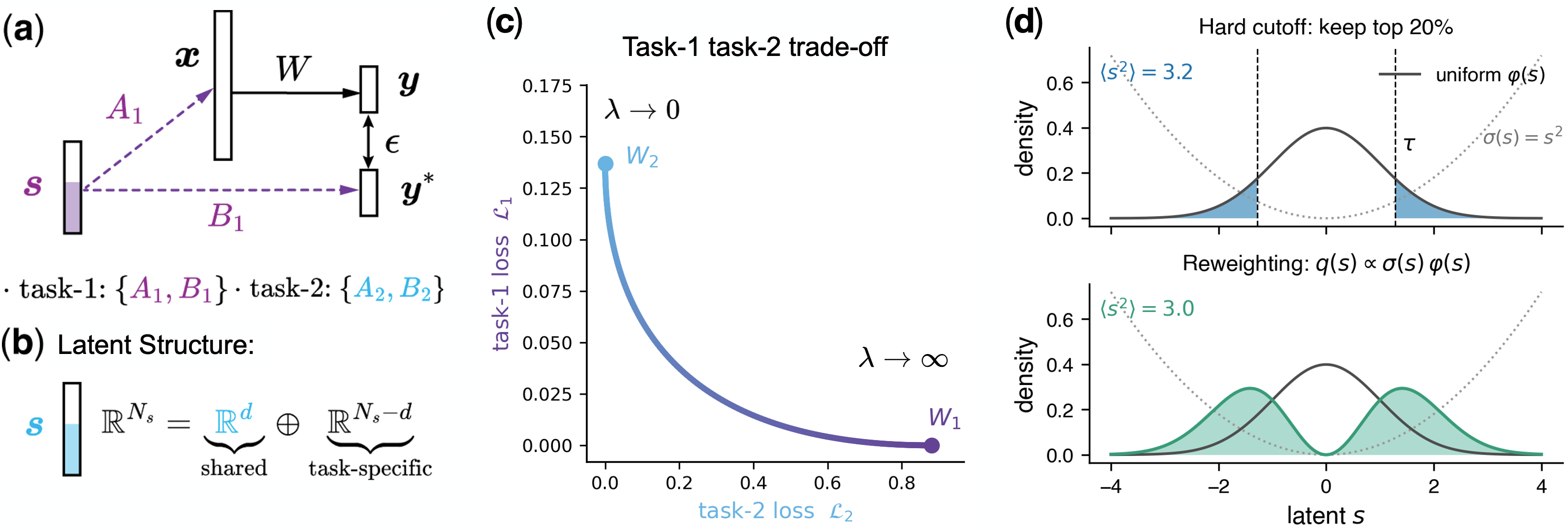}
    \caption{Model and sampling schemes.
    \textbf{(a)} Teacher-student setup: a latent $\sv$ generates the input $\xv = A_\mu \sv$ and target $\yv^* = B_\mu \sv$, and a linear student predicts $\yv = W\xv$; task-1 is defined by the maps $\{A_1, B_1\}$ and task-2 by $\{A_2, B_2\}$.
    \textbf{(b)} Latent structure: $\R^{\Ns}$ splits into a shared subspace $\R^{d}$ and a task-specific subspace $\R^{\Ns-d}$.
    \textbf{(c)} Sweeping the penalty $\lambda$ of Eq.~\eqref{eq:ridgeobj} traces the task-1/task-2 trade-off between the two endpoints $W_2=W^*_2$ ($\lambda \to 0$) and $W_2=W_1$ ($\lambda \to \infty$).
    \textbf{(d)} The two sampling schemes, illustrated on one latent direction with score $\sigma(s) = s^2$: a hard cutoff keeping the top 20\% of scores, $|s| > \tau$ (top), and score-proportional reweighting, $q(s) \propto \sigma(s)\,\varphi(s)$ (bottom). Both concentrate mass at large $|s|$ and inflate the latent variance relative to uniform sampling ($\avg{s^2} = 3.2$ and $3.0$ vs.\ $1$).}
    \vspace{-.5cm}
    \label{fig:setup}
\end{figure}

\textbf{Structured teacher-student model.\:} We extend the linear teacher-student continual-learning framework of \citet{hiratani2024disentangling} by introducing a structured latent representation for two sequential tasks, $\mu \in \{1,2\}$. 
Let $\Ns$, $\Nx$, and $\Ny$ denote the dimensions of the latent, input, and output spaces, respectively.
A latent vector $\sv \sim \mathcal{N}(0, I_{\Ns})$ is mapped through task-specific Gaussian feature and readout matrices $A_\mu \in \R^{\Nx \times \Ns}$ and $B_\mu \in \R^{\Ny \times \Ns}$ to produce input-target pairs $\xv = A_\mu \sv$, $\yv^* = B_\mu \sv$ (e.g., $\sv$ a bird's underlying attributes, $\xv$ its image, $\yv^*$ its species label or a queried trait in the CUB-200 setting~\cite{wah2011caltech}). 
A linear student $\yv = W\xv$, with $W \in \R^{\Ny \times \Nx}$, learns to match the teacher target $\yv^*$. To study how sample selection interacts with task similarity, we distinguish broadly shared features (e.g., low-level or domain-general) from task-specific features encoded independently across tasks, allowing their relative contributions to vary across samples. A minimal setup capturing this partitions the latent into a shared and a task-specific block of equal dimension $d = \Ns/2$, writing $\sv = (\sv_s, \sv_p)$
\footnote{Equal blocks are used for clarity of presentation, as any shared-to-specific dimension ratio with both blocks nonempty leaves the main conclusions unchanged. The appendix keeps the shared fraction general.}
(Fig.~\ref{fig:setup}a,b). The tasks are coupled on this partition through two similarity parameters: shared feature columns are correlated across tasks with coefficient $\rho_a$ (task-specific columns are independent), and corresponding readout columns are correlated across tasks with coefficient $\rho_b$ in both blocks (Appendix~\ref{app:model}).

\textbf{Sequential learning with constrained plasticity.\:} We work in the over-parameterized regime with aspect ratio $\gamma := \Ns/\Nx \ll 1$. We take the infinite-sample limit to isolate the effect of sample selection from finite-sample fluctuations and characterize how selection changes the training distribution (Appendix~\ref{app:finiten}). The student is evaluated on the $\mu$-th task by the population loss $\mathcal{L}_\mu[W] = \Ny^{-1} \avg{\norm{W A_\mu \sv - B_\mu \sv}^2}$, where $\avg{\cdot}$ denotes the average over the latent $\sv \sim \mathcal{N}(0, I_{\Ns})$. 
For task-1, we take the minimum-norm solution $W_1 := B_1 A_1^\dagger \approx \gamma B_1 A_1^\top$, where $A^\dagger$ denotes the Moore-Penrose pseudoinverse of $A$ and the approximation uses $A_1^{\top} A_1 \approx \gamma^{-1} I_{N_s}$ (which holds under $\gamma \ll 1$). 
Task-2 training updates the weights from $W_1$ to $W = W_1 + \Delta W$. Motivated by regularization-based continual-learning methods, we penalize the squared Euclidean distance from the task-1 weights~\citep{kirkpatrick2017overcoming, zenke2017continual, li2018explicit}:
\begin{equation}
    \Delta W_\lambda \;=\; \arg\min_{\Delta W}\;
    \frac{1}{\Ny} \avg{\norm{(W_1 + \Delta W)\,A_2\sv - B_2\sv}^2}
    \;+\; \frac{\lambda}{\gamma\Ny}\,\Frob{\Delta W}^2 .
    \label{eq:ridgeobj}
\end{equation}
We choose this simple isotropic weight penalty to focus on how data selection affects sequential learning. Sweeping $\lambda \in (0, \infty)$ traces a stability-plasticity trade-off between two endpoints: $\lambda \to \infty$ returns $W_1$ untouched, while
$\lambda \to 0$ recovers the fixed point of full task-2 training, $W^*_2 = W_1(I_{\Nx} - U_2 U_2^\top) + B_2 A_2^\dagger$, which replaces the components of $W_1$ along $\col(A_2)$ with the task-2 fit while preserving the orthogonal complement (Fig.~\ref{fig:setup}c). 
Here, the columns of $U_2$ form an orthonormal basis for $\text{col}(A_2)$. 
We study how selecting task-2 samples changes the stability-plasticity trade-off at intermediate penalties. 

\textbf{Selection and reweighting.}
In the following selection analysis, $\xv$ and $\yv^*$ denote task-2 samples unless stated otherwise.
We assign each task-2 sample a nonnegative score $\sigma(\xv,\yv^*) \ge 0$, where $(\xv, \yv^*)$ is an input-target pair for task-2. The score $\sigma(\xv, \yv^*)$ is computed before task-2 training and kept fixed throughout.
In practice, data selection often keeps the top-scoring samples under a fixed budget (Fig.~\ref{fig:setup}d, top). However, the cutoff makes the selected distribution harder to characterize analytically. We therefore begin with score-proportional reweighting (Fig.~\ref{fig:setup}d, bottom), replacing the objective in Eq.~\eqref{eq:ridgeobj} with
\begin{equation}
    \Delta W_\lambda^\sigma =
    \arg\min_{\Delta W}
    \frac{\avg{\sigma(\xv,\yv^*)\,\norm{(W_1+\Delta W)\xv-\yv^*}^2}}{\Ny\,\avg{\sigma(\xv,\yv^*)}}
    +
    \frac{\lambda}{\gamma\Ny}\Frob{\Delta W}^2.
\label{eq:weightedobj}
\end{equation}
If the score is fixed at a constant positive value for all input-target pairs, we recover the uniform sampling scenario in Eq. \ref{eq:ridgeobj}.
This formulation lets us derive how a scoring rule changes the learned solution in closed form. In Section~\ref{sec:hard-selection}, we return to hard selection and compare the two sampling rules through the variances they induce along shared and task-specific directions.

\textbf{Scoring for data value.}
We study two scoring rules that capture different notions of sample value: novelty score and residual error score. 
Novelty score is inspired by orthogonal gradient methods in continual learning, which reduce interference and forgetting by constraining updates to be orthogonal to subspaces associated with previous tasks \citep{farajtabar2020orthogonal,chaudhry2020continual, saha2021gradient}. Motivated by this principle, we hypothesize that samples with less overlap in feature space with the previous task induce less interference. Specifically, a sample that is orthogonal to the task-1 input matrix (i.e., $\xv \in \col(A_1)^\perp$) leaves task-1 predictions unchanged. The \textit{feature novelty} score measures how much of the sample lies in this subspace. Let $P_1 := A_1 (A_1^\top A_1)^{-1} A_1^\top$ denote the orthogonal projector onto $\col(A_1) \subset \R^{\Nx}$. We define the novelty score by
\begin{equation}
    \sigma_{\mathrm{nov}}(\xv) \;:=\; \norm{(I_{\Nx} - P_1)\,\xv}^2.
\label{eq:nov}
\end{equation}
Appendix~\ref{app:methods-projection} relates the novelty score to the magnitude of a sample's projected gradient in our linear setting.

The data selection literature meanwhile, has highlighted the potential value of retaining samples with large prediction errors \citep{paul2021deep,sorscher2022beyond}. This motivates our \textit{residual error} score, defined as the squared prediction error of $W_1$ on a given sample:
\begin{equation}
    \sigma_{\mathrm{res}}(\xv,\yv^*) \;:=\; \norm{W_1\xv-\yv^*}^2,
\label{eq:res}
\end{equation}
where $\yv^*$ is the task-2 target of input $\xv$. 
This score captures how poorly the task-1 model predicts each task-2 sample before further training. 

Our framework can also apply to other scoring rules. In Appendix~\ref{app:methods-connections}, we consider two other scores motivated by predictive uncertainty~\citep{settles2009active,wang2014new} and gradient-based importance sampling~\citep{katharopoulos2018not}.

\section{Theory: score-proportional reweighting}
\label{sec:reweighting}
\begin{figure}[h!]
    \centering
    \vspace{-.2cm}
    \includegraphics[width=\textwidth]{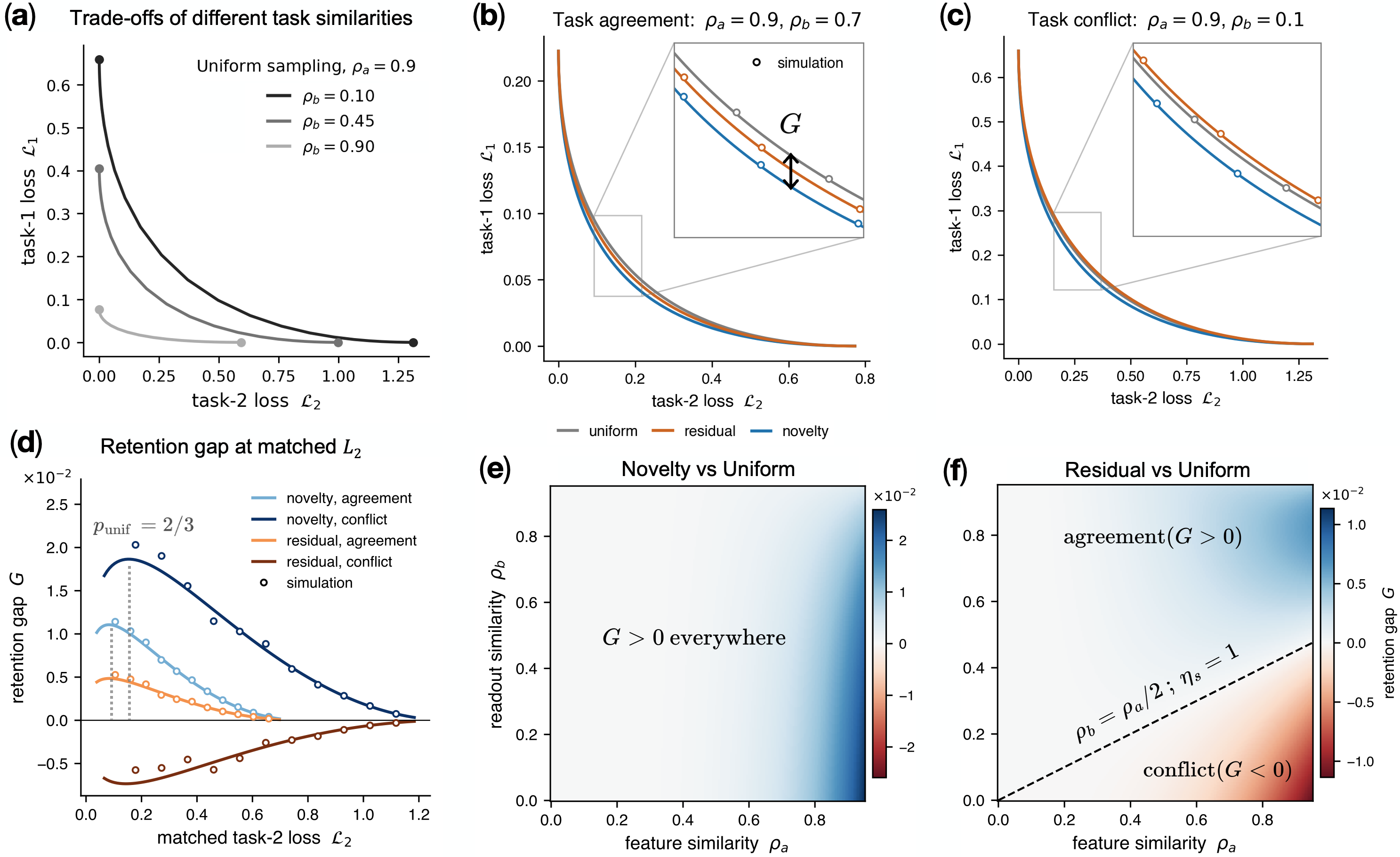}
    \caption{Score-proportional reweighting changes the stability-plasticity trade-off according to task similarity.
    \textbf{(a)} Trade-off curves under uniform data sampling at feature similarity $\rho_a = 0.9$ and readout similarity $\rho_b \in \{0.10, 0.45, 0.90\}$. Each line corresponds to a sweep of $\lambda$ from 0 to $\infty$. 
    \textbf{(b)} Under task agreement ($\rho_a = 0.9$, $\rho_b = 0.7$), novelty and residual reweighting both reduce forgetting at matched task-2 loss. 
    \textbf{(c)} Under task conflict ($\rho_a = 0.9$, $\rho_b = 0.1$), novelty improves retention while residual reweighting increases forgetting.  Lines: theory; circles: simulation. 
    \textbf{(d)} Retention gap $G$ at matched task-2 loss for novelty and residual reweighting under the agreement and conflict task pairs of (b, c): the gap vanishes at both endpoints and is largest at intermediate gains. Gray dotted lines mark the task-2 losses attained at uniform gain $p_{\mathrm{unif}}=2/3$, which maximizes the leading-order gain factor.
    \textbf{(e, f)} Retention gaps across the task plane $(\rho_a, \rho_b)$. Novelty improves retention in all nondegenerate task pairs, with larger gains at strong feature overlap and low readout similarity. Residual changes sign at the boundary $\rho_b = \rho_a/2$ (dashed line), improving retention under agreement and increasing forgetting under conflict. In panels (e,f), each scored method is evaluated at the task-2 loss attained by uniform sampling at gain $p_{\mathrm{unif}}=2/3$. See Appendix~\ref{app:sim} for simulation details.}
    \label{fig:theory}
    \vspace{-.3cm}
\end{figure}

\textbf{Task performance trade-off. \:}  
We first characterize the trade-off between task-1 retention and task-2 learning under uniform sampling without reweighting, then examine how score-based reweighting of task-2 samples changes it. Solving Eq.~\eqref{eq:ridgeobj} at leading order gives $\Delta W_\lambda \approx p\,\Delta W_{\lambda=0}$, where $\Delta W_{\lambda=0}=W^*_2-W_1$ is the full task-2 correction and $p :=  1/(1+\lambda)\in(0,1)$ (Appendix~\ref{app:solve}) characterizes the effective scaling due to regularizer $\lambda$. On task-2 inputs, this gives $W\xv=(1-p)W_1\xv+p\,\yv^*$, so $p$ directly measures the fraction of the task-2 error corrected by learning. As $\lambda\to\infty$, $p\to0$ and the student remains at the task-1 solution, whereas as $\lambda\to0$, $p\to1$ and it approaches the task-2 solution $W_2^*$ (Fig.~\ref{fig:theory}a).

Unlike the uniform sampling setting where a single scalar $p$ controls the relative balance of task-1 and task-2 learning, under the score-based reweighting, the balance between task-1 and task-2 is different between the shared and task-specific blocks. We thus denote relative fraction of task-2 learning along shared and task-specific latent directions by $p_s$ and $p_p$, respectively. Different data selection rules correspond to different $(p_s, p_p)$ pairs. Under uniform sampling, both blocks have the same gain, $p_s=p_p=p=1/(1+\lambda)$. Reweighting can favor learning in one block over the other, leading to different gains at the same penalty $\lambda$.
At leading order, the task-2 update scales the shared and task-specific components of the full correction $W_2^*-W_1$ by $p_s$ and $p_p$, respectively. Under the block approximation (Appendices~\ref{app:losses} and~\ref{app:tilted}), the population test losses are
\begin{equation}
    \mathcal{L}_1 \;=\; \tfrac{1}{2}\,\rho_a^2\,\eta_s\; p_s^2 ,
    \qquad
    \mathcal{L}_2 \;=\; \tfrac{1}{2}\,\eta_s\,(1 - p_s)^2 + \tfrac{1}{2}\,(1 - p_p)^2 ,
    \label{eq:losses}
\end{equation}
where $\eta_s := 1 - 2\rho_a\rho_b + \rho_a^2$ is the error coefficient for shared directions, while task-specific directions have coefficient one (Appendix~\ref{app:losses}). Learning in the shared directions increases $p_s$, reducing the $(1-p_s)^2$ term in $\mathcal{L}_2$ while increasing the $p_s^2$ term in $\mathcal{L}_1$. Learning in the task-specific directions by contrast increases $p_p$, reducing the $(1-p_p)^2$ term in $\mathcal{L}_2$ without changing $\mathcal{L}_1$. Thus, the relative degree of learning between the two blocks determines the stability-plasticity trade-off.

\textbf{Reweighting changes the block gains. \:}
Since inputs and targets are linear in $\sv$, the reweighted objective in Eq.~\eqref{eq:weightedobj} depends on the latent distribution only through its covariance $C = \frac{\avg{\sigma(A_2\sv,B_2\sv)\,\sv\sv^\top}}{\avg{\sigma(A_2\sv,B_2\sv)}}$. For $\gamma\ll1$, and additionally $\Ny\gg\Ns$ for residual scoring, the covariance $C$ is approximated by a diagonal matrix, $C \approx \diag(c_s I_d,\,c_p I_{\Ns-d})$ where $c_s$ and $c_p$ are scalar coefficients satisfying $c_s,c_p\geq1$ (Appendix~\ref{app:tilt}).  The gains in Eq.~\eqref{eq:losses} are therefore
(Appendix~\ref{app:tilted})
\begin{equation}
    p_s \;=\; \frac{c_s}{c_s\, + \lambda} ;
    \qquad\qquad
    p_p \;=\; \frac{c_p}{c_p\, + \lambda} .
    \label{eq:blockgains}
\end{equation}
Eqs. \ref{eq:losses} and \ref{eq:blockgains} thus map the latent covariance weighted by scoring rule $\sigma$, $C$, to the losses, $\mathcal{L}_1$ and $\mathcal{L}_2$.  
For score-proportional reweighting, the variance inflation in each latent direction is $c-1=O(1/\Ns)$.

To compare a scoring rule $\sigma$ with uniform sampling, we fix the task pair and adjust the regularization strength $\lambda$ separately for each method to achieve the same task-2 error $\mathcal{L}_2$. Let $\mathcal{L}_1^{\sigma}(\mathcal{L}_2)$ and $\mathcal{L}_1^{\mathrm{unif}}(\mathcal{L}_2)$ denote the corresponding task-1 errors. We define the retention gap as $G^{\sigma}(\mathcal{L}_2) := \mathcal{L}_1^{\mathrm{unif}}(\mathcal{L}_2) - \mathcal{L}_1^{\sigma}(\mathcal{L}_2)$. The gap is positive when the score forgets less than uniform. We find that for every task pair with $\rho_a^2 \eta_s > 0$ and every $\lambda > 0$ (Appendix~\ref{app:gap}):
\begin{equation}
    \operatorname{sign} G = \operatorname{sign}(c_p-c_s).
    \label{eq:gap-sign}
\end{equation}
When $c_p>c_s$, task-specific directions are learned more strongly than shared directions. The student can therefore match uniform sampling's task-2 performance with less learning along shared directions, and hence less forgetting. When $c_p<c_s$, the reverse holds. This ordering holds for every $\lambda>0$, which changes the gap's magnitude but not its sign.

\textbf{Task similarity determines the effect of each scoring rule.\:}
To determine the sign of $G$ for each score, we compare the extra variance it assigns to shared and task-specific directions. Since $c-1>0$ for both scores, the condition $c_p>c_s$ is equivalent to an excess-variance ratio ($\frac{c_s-1}{c_p-1}$) below one. These ratios are (Appendix~\ref{app:tilt})
\begin{equation}
    \frac{c_s^{\mathrm{nov}}-1}{c_p^{\mathrm{nov}}-1}
    =1-\rho_a^2;
    \qquad
    \frac{c_s^{\mathrm{res}}-1}{c_p^{\mathrm{res}}-1}
    =\eta_s
    =1-2\rho_a\rho_b+\rho_a^2.
\label{eq:ratios}
\end{equation}
For novelty reweighting, $1-\rho_a^2 \leq 1$, with strict inequality whenever $\rho_a>0$, independent of $\rho_b$; hence $G_{\mathrm{nov}}\geq0$ throughout the task plane. Residual reweighting changes its effect at $\rho_b=\rho_a/2$ (where $\eta_s = 1$). Below this boundary, shared directions have larger residual error and receive greater weight, increasing forgetting relative to uniform sampling at matched task-2 performance (Fig.~\ref{fig:theory}c). Above it, task-specific directions receive greater weight, improving retention (Fig.~\ref{fig:theory}b). At the boundary, $\eta_s=1$ and $c_s=c_p$, so the trade-off curve coincides with that of uniform sampling (Fig.~\ref{fig:theory}f).

To characterize the magnitude of the gap, we factorize $G$ at leading order into score, gain, and task-pair factors (Appendix~\ref{app:gap}). The score factor determines its sign, while the gain factor $(1-p_s)p_s^2$, with $p_s$ the uniform-sampling gain at matched task-2 loss, vanishes at both endpoints and peaks at $p_s=2/3$ (Fig.~\ref{fig:theory}d). The task-pair factor grows with feature overlap $\rho_a^2$ and shared-direction error $\eta_s$: overlap makes updates more disruptive to task-1, while readout disagreement increases the required correction. Together, these factors predict the largest positive novelty gaps and most negative residual gaps where features strongly overlap and readouts disagree (Fig.~\ref{fig:theory}e,f). In this conflict regime, downweighting high-residual examples reduces emphasis on interfering directions, suggesting a possible mechanism for the improved retention from favoring low-loss examples during fine-tuning~\citep{sanyal2025upweighting}.

\section{Extension to hard selection}
\label{sec:hard-selection}

\paragraph{Reweighting and hard selection favor the same block with different strengths.}
We next show that retaining the top fraction $B$ of samples by score preserves the ordering of the variance increases in the shared and task-specific blocks, $c_s-1$ and $c_p-1$, relative to the unit-variance baseline under uniform sampling. Intuitively, a sample with a high score receives more weight under reweighting and is more likely to pass the cutoff under hard selection.

\begin{figure}[h!]
    \centering
    \includegraphics[width=\textwidth]{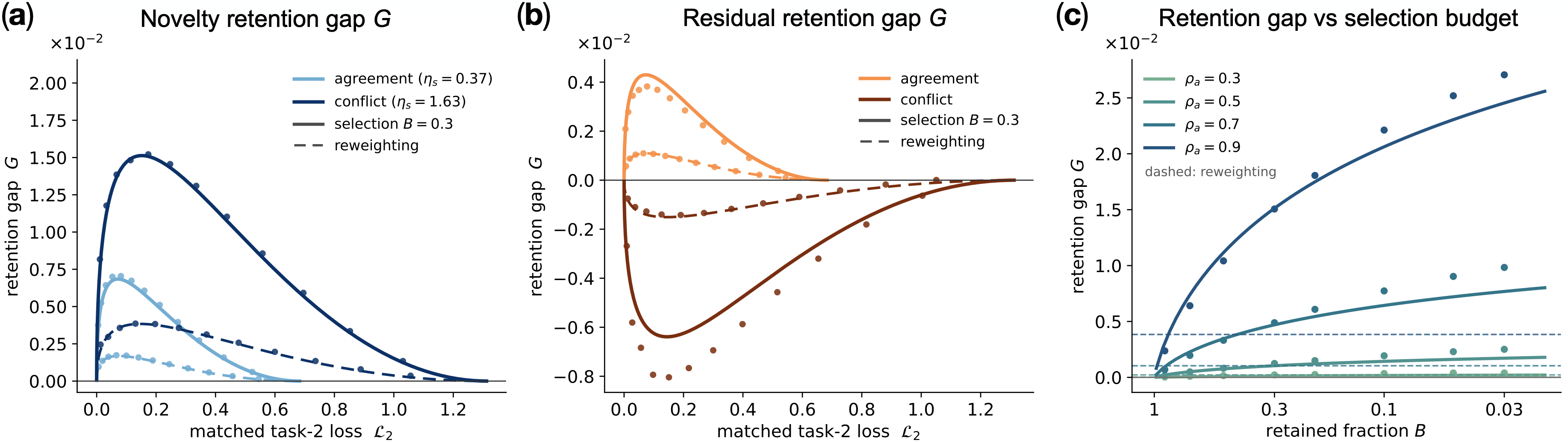}
    \caption{Hard selection and reweighting at matched task-2 loss.
    \textbf{(a, b)} Retention gaps for novelty (a) and residual scoring (b) in the agreement ($\eta_s=0.37$) and conflict ($\eta_s=1.63$) pairs. Dots are simulations. Solid curves use the Gaussian covariance prediction for hard selection at $B=0.3$, and dashed curves use the reweighted covariance in Eq.~\eqref{eq:sampling-covariances}.
    \textbf{(c)} Retention gap $G$ for novelty scoring versus retained fraction $B$, at four feature similarities $\rho_a$ and fixed readout similarity $\rho_b=0.1$. Each method is evaluated at the task-2 loss attained by uniform sampling at gain $p_{\mathrm{unif}}=2/3$. Solid curves show predictions using the Gaussian covariance approximation, dots show hard-selection simulations, and horizontal dashed lines show reweighting predictions.}
    \label{fig:hard}
\end{figure}

Both the novelty and residual scores can be written as $\sigma(\sv)=\sv^\top M\sv$, where $M$ is the positive semidefinite matrix that specifies how the chosen score weights variation in latent space. 
Let $C^{\mathrm{rw}}$ and $C^{\mathrm{sel}}$ denote the latent covariances under reweighting and hard selection, respectively. Lemma~\ref{lem:rw} gives the change under reweighting, and a Gaussian approximation gives the change under hard selection (Appendix~\ref{app:family}):
\begin{equation}
C^{\mathrm{rw}}=I_{\Ns} + \frac{2M}{\tr(M)},
\qquad
C^{\mathrm{sel}}\approx I_{\Ns} + 
\frac{2M}{\sqrt{2\tr(M^2)}}\,\frac{\varphi(z_B)}{B}.
\label{eq:sampling-covariances}
\end{equation}
Here $\varphi$ is the standard normal density. For $Z\sim\mathcal N(0,1)$, the cutoff $z_B$ satisfies $\Pr(Z>z_B)=B$, and $\varphi(z_B)/B$ is the mean of $Z$ above that cutoff.
Both expressions are proportional to the same score matrix $M$. For a given score, the Gaussian approximation therefore predicts the same ratio of shared to task-specific excess variance, $(c_s-1)/(c_p-1)$, as reweighting (Eq.~\eqref{eq:ratios}). Since reweighting and hard selection favor the same block, Eq.~\eqref{eq:gap-sign} predicts that the retention gap of hard selection relative to uniform sampling has the same sign as for reweighting (see Fig.~\ref{fig:hard}a,b for novelty and residual scoring, respectively, both at $B=0.3$).

Tightening the budget raises the mean score of the retained samples and increases the excess variance induced by selection. At a fixed, non-extreme budget, the coefficient multiplying $M$ in the covariance change is $\Theta(\sqrt{\Ns})$ times that under reweighting (Appendix~\ref{app:family}). Figure~\ref{fig:hard}c illustrates this budget dependence for novelty scoring in the conflict regime: tightening the budget increases the retention gap at matched task-2 error, with simulations supporting this trend at each feature similarity tested.

\section{CIFAR-100 in the task-conflict regime}
\label{sec:exp1}

This section and the next test the theory's qualitative predictions with empirical features and finite data: at matched new-task performance, novelty-based reweighting improves retention relative to uniform sampling, whereas residual-based reweighting worsens retention under task conflict and improves it under task agreement. We also test the prediction that hard selection preserves the sign of these effects and that tighter budgets amplify their magnitude. The main experiments use small output spaces, outside the regime assumed by the residual-score block approximation. Within the theoretical model, we verify numerically that smaller output dimensions still recover the broad retention ordering (Appendix~\ref{app:residual_finite_Ny}). We also provide larger-output experiments as complementary results closer to the assumed regime (Appendices~\ref{app:exp1} and~\ref{app:exp2}). 

\textbf{CIFAR-100 task pairs lie in the conflict regime.\:}
We first examine whether our conclusions derived for random input-target pairs hold for real image datasets by numerically evaluating the impact of data selection in domain-incremental split CIFAR-100. Here, we consider linear regression from fixed feature representations by embedding CIFAR-100 images~\citep{krizhevsky2009learning} using a frozen pretrained ViT-B/16 backbone~\citep{dosovitskiy2020image,steiner2021train}. Deep nonlinear models are studied later. 
In the feature space, $\phi(\xv)\in\R^{768}$, task pairs lie in the conflict regime, $\rho_b<\rho_a/2$. We thus expect that novelty-based data selection improves the stability-plasticity trade-off, and error-based selection worsens it. We test those predictions under reweighting and hard selection, and whether tighter selection budgets amplify the effects. For task-1, we take $V_1\in\R^{768\times k}$ ($k=20$) to be the top-$k$ PC basis of its features and define $P_\perp:=I-V_1V_1^\top$ to project onto directions orthogonal to the estimated task-1 feature subspace, with $k$ serving as a proxy for the latent dimension (Appendix~\ref{app:exp1-mapping}).

Each task classifies five classes, and the two tasks share an output head
$W \in \R^{5 \times 768}$, with corresponding class positions mapped to the same output rows. 
The estimated similarities (Fig.~\ref{fig:cifar-similarities} in Appendix~\ref{app:exp1-mapping}) occupy a narrow conflict regime: $\hat\rho_a$ concentrates around $0.7$-$0.8$, whereas $\hat\rho_b$ remains near zero (random remapping of output classes), so $\hat\rho_b < \hat\rho_a/2$ for most pairs.
Appendix~\ref{app:exp1-supp} reports experiments with 50-class outputs, where we draw 50 pairs of tasks with disjoint classes. 

\textbf{Empirical score reweighting and retention gap. \:}
We fit the task-1 head $W_1$ by ridge-regularized least squares and train task-2 using the finite-sample weighted analogue of Eq.~\eqref{eq:ridgeobj}, sweeping $\lambda_{\mathrm{emp}}$ to trace the empirical stability-plasticity trade-off (Appendix~\ref{app:exp1-mapping}, \ref{app:exp1-solve}). The two scores are adapted to empirical feature space:
\begin{equation}
    \sigma_{\mathrm{nov}}(\xv)
    =
    \frac{\norm{P_\perp\,\phi(\xv)}^2}{\norm{\phi(\xv)}^2},
    \qquad
    \sigma_{\mathrm{res}}(\xv,\yv)
    =
    \frac{\norm{W_1\,\phi(\xv)-\yv}^2}{\norm{\phi(\xv)}^2}.
    \label{eq:expscores}
\end{equation}
Both scores are normalized by squared feature norm to reduce their dependence on input magnitude. Score-proportional reweighting assigns each task-2 sample a score-proportional weight, normalized to mean 1 as under uniform sampling.
Hard selection instead keeps the top $BN$ task-2 samples by score, with $B \in \{0.7,0.5,0.3\}$ (total $N = 2500$), and is compared with a uniformly sampled subset of the same size.

Let $\epsilon_1$ and $\epsilon_2$ denote task-1 and task-2 test MSE. At matched $\epsilon_2$, we measure the relative retention gap 
    $G_{\mathrm{rel}} =
    \frac{\epsilon_1^{\mathrm{unif}}-\epsilon_1^{\mathrm{score}}}
    {\epsilon_1^{\mathrm{unif}}},$
for score = nov or res. 
Positive values indicate better task-1 retention than uniform sampling.

\begin{figure}[h!]
    \centering
    \vspace{-.5cm}
    \includegraphics[width=\textwidth]{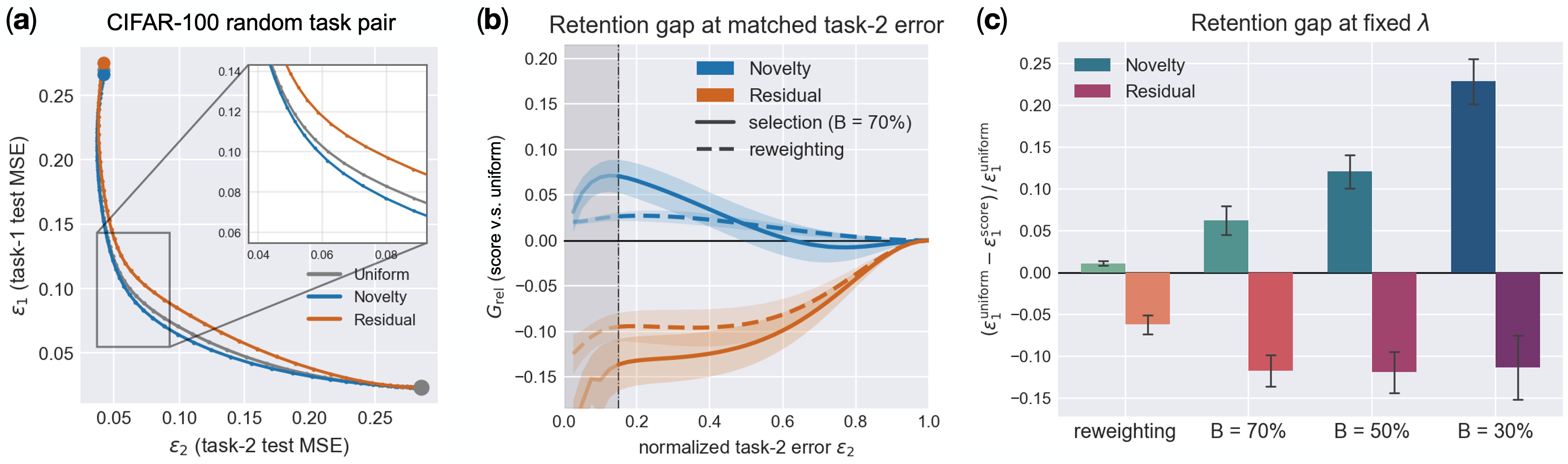}
    \caption{The predicted score ordering holds under reweighting on CIFAR-100 and is partly amplified by hard selection.
    \textbf{(a)} Trade-off curves $\epsilon_1$ vs.\ $\epsilon_2$ for one task pair under uniform, novelty, and residual score-proportional reweighting. Novelty lies below uniform and residual above, as predicted for the conflict regime; markers denote the $\lambda_{\mathrm{emp}} \to \infty$ ($W_1$) and $\lambda_{\mathrm{emp}} \to 0$ endpoints.
    \textbf{(b)} Matched-error retention gap $G_{\mathrm{rel}}$, averaged over 50 task pairs with 95\% CI bands, for score-proportional reweighting (dashed) and hard selection at $B=70\%$ (solid). Hard selection makes the residual retention gap more negative: novelty's advantage increases in the lower-error part of the matched range but approaches zero or becomes slightly negative at higher normalized task-2 error. Shaded: regions where task-2 error matching is unreliable (Appendix~\ref{app:exp1-matched}).
    \textbf{(c)} Task-1 error advantage over uniform at fixed $\lambda_{\mathrm{emp}}$ (Appendix~\ref{app:exp1-supp}), from reweighting through hard-selection budgets $B \in \{70\%,50\%,30\%\}$. Tightening the budget increases novelty's advantage, consistent with the budget dependence of Eq.~\eqref{eq:sampling-covariances}, whereas residual's disadvantage changes little across the three hard-selection budgets. Error bars: 95\% CI over task pairs. }
    \label{fig:exp}
    \vspace{-.5cm}
\end{figure}

\textbf{The predicted ordering holds, and hard selection partly amplifies it.\:}
Novelty-based reweighting improves retention while residual-based reweighting worsens it at matched task-2 error, both for individual task pairs (Figs.~\ref{fig:exp}a, \ref{fig:exp1supp}a) and on average across 50 pairs throughout the reliable mid-range (Fig.~\ref{fig:exp}b). Hard selection at $B=70\%$ amplifies residual-based selection's disadvantage and novelty-based selection's advantage at lower task-2 errors, although novelty's mean gap approaches zero and becomes slightly negative at higher errors.
We also evaluate selection without retuning regularization. We fix $\lambda_\mathrm{emp}$ across budgets and compare both tasks' errors with random subsets of the same size. This complements the matched-task-2-error comparison by allowing both retention and new-task performance to vary. Tightening the budget from $B=70\%$ to $30\%$ increases novelty's retention advantage (Fig.~\ref{fig:exp}c). Across these budgets, novelty's mean relative reduction in task-1 error also exceeds its mean relative increase in task-2 error compared to uniform selection (Fig.~\ref{fig:exp1supp}b).



Finally, we test whether the score ordering persists beyond a linear readout, using a two-layer MLP on frozen features (Appendix~\ref{app:exp1-nonlinear}) and end-to-end CIFAR-100 fine-tuning (Appendix~\ref{app:exp1-e2e}). These nonlinear experiments compare methods at fixed data budgets and training schedules without matching current-task loss.
Both recover the conflict-regime retention ordering: novelty $>$ random $>$ residual. In the two-task end-to-end experiment, task-2 accuracy is similar at the $70\%$ budget, while novelty's retention advantage at $30\%$ comes with a slightly lower task-2 accuracy. Five-task end-to-end training also recovers this ordering for task-1 retention and average retention over earlier tasks, with a sizable retention advantage for novelty over random selection at a small cost in current-task accuracy (Fig.~\ref{fig:cifar-e2e-seq}).
\section{Experiments spanning the task-similarity plane}
\label{sec:exp23}

\begin{figure}[h!]
    \centering
    \includegraphics[width=\textwidth]{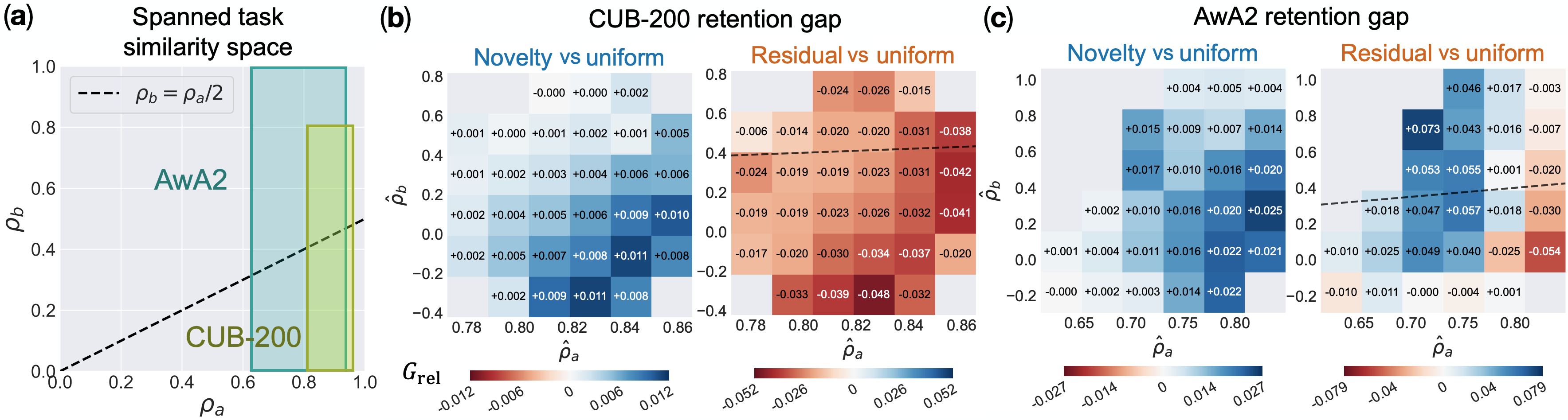}
    \caption{Attribute-regression tasks cover a broader range of task similarities and qualitatively support the predicted retention gap structure.
    \textbf{(a)} Approximate regions of the estimated task-similarity plane
    $(\hat{\rho}_a,\hat{\rho}_b)$ covered by CUB-200 and AwA2 task pairs; dashed: the predicted boundary $\rho_b=\rho_a/2$. AwA2 spans a broader range.
    \textbf{(b)} CUB-200 retention gap at matched task-2 error under score-proportional reweighting, for novelty (left) and residual (right), binned on the estimated $(\hat\rho_a,\hat\rho_b)$ plane. Novelty's retention gains and residual's retention losses are largest in the high-$\hat\rho_a$, low-$\hat\rho_b$ region.
    \textbf{(c)} AwA2 covers a wider region of the task plane. The residual gap changes sign, with positive gaps in the agreement regime.}
    \label{fig:span}
    \vspace{-.5cm}
\end{figure}

In CIFAR-100 classification, output classes are randomly remapped, and thus, most task pairs are placed in a narrow conflict regime. However, in real continual learning tasks, task similarity may deviate from this range. Moreover, to confirm whether the flip predicted from the theory (Fig. \ref{fig:theory}f) holds for non-random data, we need to examine a broader range of feature and readout similarities. Therefore, we next turn to attribute regression. 
Here, readout similarity reflects how attribute mappings transfer across tasks and can be positive, rather than being centered near zero by random class remapping. 
We use CUB-200~\citep{wah2011caltech} and AwA2~\citep{xian2018zero}, with task constructions that cover broader parts of the $(\rho_a,\rho_b)$ plane (Fig.~\ref{fig:span}a). Both use the frozen-feature pipeline as CIFAR-100 classification, with a ViT-S/16 backbone and PCA to 100 dimensions (Appendix~\ref{app:exp2-data}).
 
\textbf{CUB-200 varies readout similarity at high feature overlap. \:}
CUB-200 contains 200 bird species with approximately 30 training images per class, providing a sparse finite-data test of the population-level prediction. Each task contains 10 species and regresses onto a different group of annotated attributes, such as back color for task-1 and crown color for task-2 (Appendix~\ref{app:exp2-tasks}). Because all classes are birds, the estimated feature similarity $\hat\rho_a$ remains high. Changing the pair of attribute groups instead varies $\hat\rho_b$, producing task pairs predominantly in the conflict regime (Fig.~\ref{fig:span}a).
 
\textbf{AwA2 extends into the agreement regime. \:}
AwA2 contains 50 more visually diverse animal classes. Tasks use disjoint class subsets but regress onto the same eight attributes, fixed across all pairs and chosen for readout transferability. These attributes allow high readout similarity across tasks. To broaden the range of readout similarities without changing feature similarity, we permute attribute assignments across varying subsets of task-2 output dimensions (Appendix~\ref{app:exp2-tasks}). The resulting task pairs span $\hat\rho_a\approx0.6$-$0.8$ and cover readout similarities ranging from low values to $\hat\rho_b\approx1$, including pairs in the predicted agreement regime.

\textbf{The retention gap broadly follows task similarity. \:}
For both datasets, we compute the relative retention gap $G_{\mathrm{rel}}$ at matched task-2 test error under score-proportional reweighting. We average the gap over the reliably matched mid-range of each trade-off curve, then average across task pairs within bins on the estimated $(\hat\rho_a,\hat\rho_b)$ plane (Appendix~\ref{app:exp2-tasks}). 

The observed structure broadly follows the theory (Fig.~\ref{fig:span}b,c). Novelty gains are concentrated where feature overlap is strong and readout similarity is low, where residual reweighting also shows substantial forgetting. On AwA2, the residual gap transitions between negative and positive values across the task plane, qualitatively consistent with the predicted dependence on task similarity, although the transition does not coincide with $\hat\rho_b=\hat\rho_a/2$. CUB-200 residual gaps remain negative above this estimated boundary. Differences between the empirical representations and the model assumptions, together with the approximate mapping from measured similarities to model parameters, may contribute to these deviations. Similar qualitative patterns persist under hard selection across budgets from $B=70\%$ to $30\%$ (Fig.~\ref{fig:exp2supp}) and in larger-output experiments closer to the dimensional regime of the residual analysis (Figs.~\ref{fig:exp2supp2} and~\ref{fig:exp2supp3}).

\section{Discussion}

Using two scoring rules, our framework explains how prioritizing training examples affects learning and retention depending on the relationship between successive tasks. In the model, each rule's effect is determined by how it allocates learning between shared and task-specific directions at matched new-task performance. The framework also extends to other scoring rules, including those based on predictive uncertainty and gradient magnitude (Appendix~\ref{app:methods-connections}). Feature novelty consistently favors directions that can be learned with less interference and therefore improves the stability-plasticity trade-off. The effect of residual scoring depends on task similarity: prioritizing high-error samples helps when the two tasks are sufficiently aligned, but increases forgetting when shared features support conflicting outputs (Fig.~\ref{fig:theory}). 
Within the block approximation, hard selection preserves this qualitative ordering and can amplify the retention effects predicted from reweighting as the budget tightens (Fig.~\ref{fig:hard}). 

Our experiments qualitatively support the prediction that the effect of a scoring rule on retention depends on the relationship between tasks (Sections~\ref{sec:exp1} and~\ref{sec:exp23}). In five-task simulations, residual reweighting improves retention under sustained task agreement and worsens it under sustained conflict (Appendix~\ref{app:five-task}), and five-task linear CIFAR-100 experiments recover the conflict-regime ordering at matched current-task loss (Appendix~\ref{app:exp1-five-task}). This ordering also appears in nonlinear CIFAR-100 experiments at fixed data budgets, both with frozen features and during end-to-end fine-tuning (Appendices~\ref{app:exp1-nonlinear} and~\ref{app:exp1-e2e}). Together, these results suggest that selecting training samples with task relationships in mind is a factor worth considering in sequential learning.

\textbf{Limitations.\:}
Our theory assumes fixed feature representations to isolate how data selection affects learning and retention. Extending the analysis to jointly evolving representations remains an open direction for end-to-end continual learning. In our model, both shared and task-specific features contribute to the target outputs. A natural extension is to study domain shifts in which the prediction task remains the same and domain-specific features affect the inputs but not the targets. We also leave the effects of input and label noise, and how selection interacts with other continual-learning mechanisms, for future study.

\clearpage
\newpage

\subsection*{AI use statement}
The authors formulated the research question and the main theoretical conjectures. We used generative AI tools to help with literature searches and summaries, dataset preparation, changes to experimental settings, algebraic derivations, and manuscript drafting and editing. We take responsibility for the analysis and the manuscript.

\subsection*{Reproducibility statement}
Code for the simulations in Figs.~1 and~2 and the linear CIFAR-100 experiments in Fig.~4 is available at \url{https://github.com/cici-xingyu-zheng/DS4CL}.
Code for the remaining simulations and experiments will be added to the same repository.
Full theoretical derivations are provided in Appendices~A-C, and experimental details are given in Appendices~D and~E.

\bibliography{citations}
\bibliographystyle{iclr2027_conference}

\newpage
\appendix

\section{Derivation for reweighting analysis}
\label{app:theory}
Throughout the appendix, ``at leading order'' refers to the strongly over-parameterized regime, $\Nx \to \infty$ at fixed and small aspect ratio $\gamma = \Ns/\Nx$, and it bundles two error scales that we keep distinct. 
Individual entries of the feature Gram and cross-overlap matrices fluctuate around their expectations at scale $O(\sqrt{\Nx}/\Ns)$, which is $O(\Nx^{-1/2})$ relative to the diagonal Gram scale $\gamma^{-1}$; these fluctuations vanish as $\Nx\to\infty$ at fixed $\gamma$.
In our calculation, we also replace the full Gram matrix by $\gamma^{-1}I_{\Ns}$, particularly inside an inverse such as $(A_2^\top A_2+\lambda /\gamma I)^{-1}$, neglecting the variation across its eigenvalues. Their relative spread is of order $\sqrt{\gamma}$, so this approximation requires small $\gamma$; its error does not vanish as $\Nx\to\infty$ at fixed $\gamma$.
The block approximation for the residual score requires additional dimensional assumptions, which we discuss in Appendix~\ref{app:tilt}. Throughout this appendix, we retain a general shared fraction $\alpha := d/\Ns \in (0,1)$; the main text uses equal blocks, $\alpha=1/2$.

\subsection{Model conventions and concentration facts}
\label{app:model}
\paragraph{Coupling construction.} Write $\bm{a}_{\mu,i}$ and $\bm{b}_{\mu,i}$ for the $i$-th columns of $A_\mu$ and $B_\mu$, respectively: these specify how latent direction $i$ contributes to the input and target. The task-1 matrices have i.i.d.\ $\mathcal{N}(0,\Ns^{-1})$ entries. Let $\tilde{\bm{a}}_{2,i}$ and $\tilde{\bm{b}}_{2,i}$ be other independently drawn Gaussian columns with the same entry distribution, independent of the task-1 matrices and of one another. We construct task 2 by
\begin{equation}
\bm{a}_{2,i} = \rho_a\,\bm{a}_{1,i} + \sqrt{1-\rho_a^2}\,\tilde{\bm{a}}_{2,i} \quad (i\le d),
\qquad
\bm{b}_{2,i} = \rho_b\,\bm{b}_{1,i} + \sqrt{1-\rho_b^2}\,\tilde{\bm{b}}_{2,i} \quad (\text{all }i).
\label{eq:couplings}
\end{equation}
For task-specific feature columns ($i>d$), we set $\bm{a}_{2,i}=\tilde{\bm{a}}_{2,i}$.

\paragraph{Preliminary identities.} Two facts are used repeatedly below. First, latent averages of squared linear maps are Frobenius norms: for any matrix $X$, $\avg{\norm{X\sv}^2} = \tr\big(X^\top X \avg{\sv\sv^\top}\big) = \Frob{X}^2$, since $\norm{X\sv}^2$ equals its own trace and $\avg{\sv\sv^\top} = I_{\Ns}$. This converts every population loss into a Frobenius norm. Second, the random feature maps concentrate: a column has $\avg{\norm{\bm{a}_{\mu,i}}^2}_{A} = \Nx/\Ns = \gamma^{-1}$ with relative fluctuation $O(\Nx^{-1/2})$, while inner products of independent columns are zero-mean sums of $\Nx$ terms, of size $O(\sqrt{\Nx}/\Ns)$, smaller than the diagonal entries by the same relative factor, so the Gram matrix concentrates,
\begin{equation}
A_\mu^\top A_\mu \;\approx\; \gamma^{-1} I_{\Ns},
\label{eq:gram}
\end{equation}
and, applying the same argument to Eq.~\eqref{eq:couplings} entrywise ($\bm{a}_{2,i}^\top \bm{a}_{1,i} = \rho_a \norm{\bm{a}_{1,i}}^2 + \sqrt{1-\rho_a^2}\,\tilde{\bm{a}}_{2,i}^\top \bm{a}_{1,i}$, the second term fresh and hence subleading), so does the cross-overlap,
\begin{equation}
A_2^\top A_1 \;\approx\; \gamma^{-1} D_{\rho},
\label{eq:crossgram}
\end{equation}
where $D_{\rho}$ is a diagonal matrix whose $i$-th diagonal element is $[D_{\rho}]_{ii} = \rho_a$ if $i$-th latent is shared, and $[D_{\rho}]_{ii} = 0$ if not shared. 

\paragraph{Task-1 solution and the error matrix.} Training on task-1 minimizes the population loss $\mathcal{L}_1[W] = \Ny^{-1}\avg{\norm{W A_1 \sv - B_1 \sv}^2} = \Ny^{-1}\Frob{W A_1 - B_1}^2$. Since $\Nx > \Ns$, $A_1$ has full column rank almost surely and the loss attains zero on the solution set of $W A_1 = B_1$; the minimum-norm solution of this system is given by the pseudoinverse, $W_1 = B_1 A_1^\dagger$ with $A_1^\dagger = (A_1^\top A_1)^{-1} A_1^\top$, so that $W_1 A_1 = B_1$ exactly and $\mathcal{L}_1[W_1] = 0$. By Eq.~\eqref{eq:gram}, $(A_1^\top A_1)^{-1} \approx \gamma I_{\Ns}$, giving the main-text expression $W_1 \approx \gamma B_1 A_1^\top$. The student then enters task-2 carrying the error matrix
\begin{equation}
\mathcal{E} \;:=\; B_2 - W_1 A_2 \;\approx\; B_2 - \gamma B_1 A_1^\top A_2 .
\label{eq:Edef}
\end{equation}
This matrix describes the task-2 prediction error before learning and determines the residual score derived in Appendix~\ref{app:tilt}.

\subsection{The regularized update: solution, gain form, and endpoints}
\label{app:solve}

Substituting $(W_1 + \Delta W) A_2 \sv - B_2 \sv = \Delta W A_2 \sv - \mathcal{E} \sv$ into Eq.~\eqref{eq:ridgeobj} and averaging over the latent, the objective becomes $\Ny^{-1} \Frob{\Delta W A_2 - \mathcal{E}}^2 + \lambda (\gamma\Ny)^{-1} \Frob{\Delta W}^2$, so fitting task-2 from $W_1$ is equivalent to fitting the error matrix $\mathcal{E}$. The objective is strictly convex for $\lambda > 0$, and its gradient vanishes at
\[
\big(\Delta W A_2 - \mathcal{E}\big) A_2^\top + \tfrac{\lambda}{\gamma}\, \Delta W = 0
\qquad\Longrightarrow\qquad
\Delta W \big(A_2 A_2^\top + \tfrac{\lambda}{\gamma} I_{\Nx}\big) = \mathcal{E}\, A_2^\top .
\]
Using the push-through identity $A^\top (A A^\top +  \tfrac{\lambda}{\gamma} I_{\Nx})^{-1} = (A^\top A +  \tfrac{\lambda}{\gamma} I_{\Ns})^{-1} A^\top$, the unique solution is
\begin{equation}
\Delta W_\lambda \;=\; \mathcal{E}\, \big(A_2^\top A_2 +  \tfrac{\lambda}{\gamma} I_{\Ns}\big)^{-1} A_2^\top .
\label{eq:exactsolve}
\end{equation}
Its row space lies inside $\col(A_2)$ at every $\lambda$, so directions orthogonal to all task-2 features are not updated.

\paragraph{Gain form.} By the concentration \eqref{eq:gram}, $\big(A_2^\top A_2 + \tfrac{\lambda}{\gamma}  I\big)^{-1} \approx \frac{\gamma}{1+\lambda} I_{\Ns}$, so
\[
\Delta W_\lambda \;\approx\; \frac{\gamma}{1+\lambda}\; \mathcal{E} A_2^\top
\;=\; p\; \underbrace{\gamma\, \mathcal{E} A_2^\top}_{\approx\, \Delta W_{\lambda = 0}},
\qquad
p = \frac{1}{1+\lambda},
\]
where $\Delta W_{\lambda = 0} = \mathcal{E} (A_2^\top A_2)^{-1} A_2^\top \approx \gamma \mathcal{E} A_2^\top$ is the $\lambda = 0$ solution. This is the main-text statement $\Delta W_\lambda \approx p\, \Delta W_{\lambda = 0}$. Applying the update to a sample $\xv = A_2 \sv$ and using Eq.~\eqref{eq:gram} once more, $\Delta W_\lambda\, \xv \approx p\, \mathcal{E} \sv = p\,(\yv^* - W_1 \xv)$, so the prediction is the convex combination $W\xv = (1-p)\, W_1 \xv + p\, \yv^*$, and the gain $p$ is the fraction of the old student's error removed on every sample.

\paragraph{Endpoints.} As $\lambda \to \infty$, $\Delta W_\lambda \to 0$ and the student remains at $W_1$. As $\lambda \to 0$, Eq.~\eqref{eq:exactsolve} gives, exactly,
\[
W \;=\; W_1 + \mathcal{E} \big(A_2^\top A_2\big)^{-1} A_2^\top
\;=\; W_1 \Big( I_{\Nx} - A_2 \big(A_2^\top A_2\big)^{-1} A_2^\top \Big) + B_2 A_2^\dagger ;
\]
the matrix $A_2 (A_2^\top A_2)^{-1} A_2^\top$ is symmetric, idempotent, and has range $\col(A_2)$, hence equals the orthogonal projector $U_2 U_2^\top$, and the limit is the fixed point $W^*_2 = W_1(I_{\Nx} - U_2 U_2^\top) + B_2 A_2^\dagger$ of full task-2 training \citep{hiratani2024disentangling}, as stated in the main text.

\subsection{Losses in blocked form}
\label{app:losses}

\paragraph{Error contraction per task.} Right-multiplying Eq.~\eqref{eq:exactsolve} by $A_2$ and using Eq.~\eqref{eq:gram}, $\Delta W_\lambda A_2 \approx p\, \mathcal{E}$, so the task-2 error matrix contracts uniformly, $W A_2 - B_2 = -\mathcal{E} + \Delta W_\lambda A_2 \approx -(1 - p)\, \mathcal{E}$. For task-1, $W_1 A_1 = B_1$ gives $W A_1 - B_1 = \Delta W_\lambda A_1$; inserting Eq.~\eqref{eq:exactsolve} and the cross-overlap \eqref{eq:crossgram},
\[
\Delta W_\lambda A_1 \;\approx\; \frac{\gamma}{1+\lambda}\, \mathcal{E}\, \big(A_2^\top A_1\big)
\;\approx\; \mathcal{E}\; p D_{\rho},
\]
so the task-1 error along direction $i$ is the same error column that drives task-2 learning, scaled by the overlap $\rho_i$ and the gain. When the gain differs by block (Appendix~\ref{app:tilted}), the same computations hold blockwise with $(p_s, p_p)$.

\paragraph{Column norms of $\mathcal{E}$ and the weight $\eta_s$.} The $i$-th column of $\mathcal{E} \approx B_2 - \gamma B_1 A_1^\top A_2$ is $\bm{b}_{2,i} - \gamma B_1 A_1^\top \bm{a}_{2,i}$. The vector $A_1^\top \bm{a}_{2,i}$ is the $i$-th column of $A_1^\top A_2$, which by Eq.~\eqref{eq:crossgram} has a single dominant entry, $\rho_i \gamma^{-1}$ in position $i$; the subleading entries contribute only $O(\gamma)$ to squared norms, so at leading order $\gamma B_1 A_1^\top \bm{a}_{2,i} \approx \rho_i\, \bm{b}_{1,i}$ and the column is $\bm{b}_{2,i} - \rho_i\, \bm{b}_{1,i}$. On a specific direction ($\rho_i = 0$) this is $\bm{b}_{2,i}$, with mean squared norm $\Ny/\Ns$. On a shared direction, inserting the readout coupling \eqref{eq:couplings},
\[
\bm{b}_{2,i} - \rho_a \bm{b}_{1,i} \;=\; (\rho_b - \rho_a)\, \bm{b}_{1,i} + \sqrt{1 - \rho_b^2}\; \tilde{\bm{b}}_{2,i},
\]
a sum of two independent zero-mean vectors, so the squared norms add:
\[
\avg{\norm{\mathcal{E}_{:,i}}^2}_{A,B}
\;=\; \Big[ (\rho_b - \rho_a)^2 + 1 - \rho_b^2 \Big] \frac{\Ny}{\Ns}
\;=\; \big( 1 - 2\rho_a \rho_b + \rho_a^2 \big) \frac{\Ny}{\Ns}
\;=\; \eta_s\, \frac{\Ny}{\Ns} .
\]
The scalar $\eta_s$ of the main text is the mean squared size of a shared error column: the old student carries a $\rho_a$-scaled copy of the task-1 readout onto each shared direction, which cancels against the target where the readouts agree (the $-2\rho_a\rho_b$ term) and adds to the error where they do not (the $+\rho_a^2$ term). Distinct columns involve independent readout columns at leading order and are uncorrelated.

\paragraph{Assembling the losses.} The squared Frobenius norm is the sum of squared column norms, so the contractions above give
\[
\mathcal{L}_2 \;=\; \frac{1}{\Ny} \sum_i (1 - p_i)^2\, \avg{\norm{\mathcal{E}_{:,i}}^2}_{A,B}
\;=\; \frac{1}{\Ns} \sum_i \eta_i\, (1 - p_i)^2 ,
\qquad
\mathcal{L}_1 \;=\; \frac{1}{\Ns} \sum_i \rho_i^2\, \eta_i\, p_i^2 ,
\]
with $\eta_i = \eta_s$ on shared and $1$ on specific directions; summing $\alpha \Ns$ shared terms at gain $p_s$ and $(1 - \alpha)\Ns$ specific terms at gain $p_p$ yields the blocked form
\begin{equation}
\mathcal{L}_2 \;=\; \alpha\,\eta_s\,(1 - p_s)^2 + (1-\alpha)\,(1 - p_p)^2 ,
\qquad
\mathcal{L}_1 \;=\; \alpha\,\rho_a^2\,\eta_s\; p_s^2 ,
\label{eq:lossesgen}
\end{equation}
which at equal blocks, $\alpha = 1/2$, is Eq.~\eqref{eq:losses} of the main text. Evaluating at the endpoints, $\mathcal{L}_2[W_1] = \alpha \eta_s + (1 - \alpha)$ at $p \equiv 0$ and $\mathcal{L}_1[W_2^*] = \alpha \rho_a^2 \eta_s$ at $p \equiv 1$; with $\mathcal{L}_1[0] = \Ny^{-1} \Frob{B_1}^2 = 1$ for the untrained student, the $\alpha = 1$ retention $1 - \rho_a^2 (\rho_a^2 - 2\rho_a\rho_b + 1)$ reproduces the closed form of \citet{hiratani2024disentangling}.

\subsection{Scores in latent space and covariance rescaling}
\label{app:tilt}

Here we derive the reweighted covariance $C$ and the per-block inflations $(c_s, c_p)$ used in the main text, starting from the scores as defined on samples.

\paragraph{Latent form of the scores.} Because the sample is a linear function of the latent, each score is a quadratic form in $\sv$. For novelty, idempotency of the projector gives
\[
\sigma_{\mathrm{nov}}(\xv) \;=\; \norm{(I_{\Nx} - P_1)\, A_2 \sv}^2 \;=\; \sv^\top \Sigma_\perp\, \sv ,
\qquad
\Sigma_\perp := A_2^\top (I_{\Nx} - P_1)\, A_2 .
\]
For residual, the per-sample error of the task-1 student is $W_1 \xv - \yv^* = (W_1 A_2 - B_2)\sv = -\mathcal{E} \sv$, so
\[
\sigma_{\mathrm{res}}(\xv, \yv^*) \;=\; \sv^\top R\, \sv ,
\qquad
R := \mathcal{E}^\top \mathcal{E} ,
\]
the quadratic form of the error matrix \eqref{eq:Edef}. Both matrices are positive semidefinite, each being the Gram matrix of a set of columns, so the scores are nonnegative. Below we write $M$ for either score matrix.

\paragraph{Block approximation of the score matrices.}
For novelty, projecting onto $\col(A_1)^\perp$ removes the component inherited from task-1. Under the small-$\gamma$ approximation, the remaining squared column norms concentrate around $(1-\rho_a^2)\gamma^{-1}$ on shared directions and $\gamma^{-1}$ on task-specific directions. For residual scoring, Appendix~\ref{app:losses} gives the corresponding mean squared column norms, $\eta_s\Ny/\Ns$ and $\Ny/\Ns$. These quantities define the block approximations
\begin{equation}
\Sigma_\perp \;\approx\; \gamma^{-1}
\begin{pmatrix}
(1-\rho_a^2)I_d & 0 \\
0 & I_{\Ns-d}
\end{pmatrix},
\qquad
R \;\approx\; \frac{\Ny}{\Ns}
\begin{pmatrix}
\eta_s I_d & 0 \\
0 & I_{\Ns-d}
\end{pmatrix}.
\label{eq:Mblocks}
\end{equation}

For the residual score, concentration of the full matrix around its block mean additionally assumes $\Ny\gg\Ns$. Using the feature Gram and cross-overlap approximations of Eqs.~\eqref{eq:gram}-\eqref{eq:crossgram}, off-diagonal entries of $R$ have zero mean and typical magnitude of order $\Ny^{-1/2}$ relative to the corresponding diagonal scale. Individual off-diagonal entries are therefore smaller, but their collective contribution need not be negligible when $\Ny$ is comparable to or smaller than $\Ns$. 

At smaller output dimensions, the block energies still provide a qualitative interpretation of residual scoring by describing its average emphasis on shared and task-specific directions. We therefore examine how finite output dimension affects the retention gap $G$ (Appendix~\ref{app:residual_finite_Ny}) and additionally report experiments with output dimensions larger than the assumed latent dimensions (Appendices~\ref{app:exp1} and~\ref{app:exp2}), bringing the evaluation closer to the regime of the block approximation.

Below, we write $M\approx\diag(m_sI_d,m_pI_{\Ns-d})$ for either score matrix. Under these approximations, the score matrices and the feature Gram matrix are scalar on the same shared and task-specific blocks, allowing the blockwise solution in Appendix~\ref{app:tilted}.

\paragraph{Reweighting as a change of distribution.}
The normalized data term in Eq.~\eqref{eq:weightedobj} can be written as
\[
\frac{\avg{\sigma(\sv)\,\norm{(\Delta W A_2-\mathcal{E})\sv}^2}}
{\Ny\,\avg{\sigma(\sv)}}
=
\frac{1}{\Ny}\E_q\!\left[\norm{(\Delta W A_2-\mathcal{E})\sv}^2\right],
\qquad
q(\sv):=\frac{\sigma(\sv)\,\varphi(\sv)}{\avg{\sigma(\sv)}},
\]
where $\varphi$ is the standard Gaussian density and $\sigma(\sv)=\sv^\top M\sv$. Thus score-proportional reweighting is equivalent to changing the latent training distribution from $\varphi$ to $q$, while leaving the regularizer unchanged. Because the squared residual is quadratic in $\sv$, this change enters the objective only through the second moment $C:=\E_q[\sv\sv^\top]$, giving the covariance-rescaling view used in the main text.

\begin{lemma}[Reweighted covariance]
\label{lem:rw}
For any nonzero symmetric positive semidefinite score matrix $M$,
\begin{equation}
C \;:=\; \avg{\sv \sv^\top}_q \;=\; I_{\Ns} + \frac{2M}{\tr(M)} \,;
\label{eq:tiltexact}
\end{equation}
in particular $\tr C = \Ns + 2$ for every quadratic score, so reweighting only redistributes a fixed total of extra variance across directions.
\end{lemma}

\begin{proof}
A reweighted average is a ratio of two ordinary Gaussian averages: writing $\avg{\cdot}_q$ for the average under $q$, for any observable $g$,
\[
\avg{g(\sv)}_q \;=\; \int g(\sv)\, q(\sv)\, d\sv \;=\; \frac{\avg{g(\sv)\, \sigma(\sv)}}{\avg{\sigma(\sv)}} .
\]
The normalizer is the average score of an unselected sample: with $\sigma(\sv) = \sum_{kl} M_{kl}\, s_k s_l$ and $\avg{s_k s_l} = \delta_{kl}$,
\[
\avg{\sv^\top M \sv} \;=\; \sum_{kl} M_{kl}\, \delta_{kl} \;=\; \tr(M),
\]
so the overall scale of $M$ drops out of every reweighted average. For the second moment, the numerator is $\avg{s_i s_j\, \sv^\top M \sv} = \sum_{kl} M_{kl}\, \avg{s_i s_j s_k s_l}$, a Gaussian fourth moment given by Wick's rule, the sum over the three ways of pairing the four indices:
\[
\avg{s_i s_j s_k s_l} \;=\; \delta_{ij}\delta_{kl} + \delta_{ik}\delta_{jl} + \delta_{il}\delta_{jk} .
\]
Contracting with the symmetric $M_{kl}$, the first pairing yields $\delta_{ij} \sum_k M_{kk} = \delta_{ij}\, \tr(M)$, and the second and third each yield $M_{ij}$, so $\avg{s_i s_j\, \sv^\top M \sv} = \delta_{ij}\, \tr(M) + 2 M_{ij}$. Dividing numerator by normalizer gives Eq.~\eqref{eq:tiltexact}; taking the trace gives $\tr C = \Ns + 2$. No concentration or large-$\Ns$ limit is used.
\end{proof}

\paragraph{Per-block inflation.} Substituting the block approximation \eqref{eq:Mblocks} into Eq. \eqref{eq:tiltexact} gives,
with the same relative corrections,
\begin{equation}
C \;\approx\; \diag\big(c_s I_d,\; c_p I_{\Ns - d}\big),
\qquad
c = 1 + \frac{2m}{\tr(M)} \;\geq\; 1 .
\label{eq:cdef}
\end{equation}
Each latent direction keeps its unit variance and gains the extra variance
\begin{equation}
c - 1 \;=\; \frac{2m}{\tr(M)} \;=\; O(1/\Ns),
\label{eq:extravar}
\end{equation}
proportional to the weight $m$ of its block. This is the per-block inflation used in the main text, larger on the block the score weights more. The normalizer $\tr(M)$ cancels from the ratio between blocks,
\[
\frac{c_s - 1}{\,c_p - 1\,} \;=\; \frac{m_s}{m_p}\,,
\]
and reading the block weights off the concentrated score matrices \eqref{eq:Mblocks}, $(m_s, m_p) \propto (1 - \rho_a^2,\, 1)$ for novelty and $(m_s, m_p) \propto (\eta_s,\, 1)$ for residual, which gives Eq.~\eqref{eq:ratios} of the main text.

\subsection{The reweighted solution}
\label{app:tilted}

Under the reweighted latent distribution with covariance $C$, the objective becomes
\[
\frac{1}{\Ny}\tr\!\left[
(\Delta W A_2-\mathcal{E})^\top
(\Delta W A_2-\mathcal{E})\,C
\right]
+\frac{\lambda}{\gamma\Ny}\Frob{\Delta W}^2.
\]
For $\lambda>0$, this objective is strictly convex. Setting its gradient to zero gives
\[
\Delta W\big(A_2CA_2^\top+\tfrac{\lambda}{\gamma} I_{\Nx}\big)
=\mathcal{E}CA_2^\top.
\]
Solving and applying the weighted push-through identity yields
\begin{equation}
\begin{aligned}
\Delta W_\lambda
&=\mathcal{E}CA_2^\top
\big(A_2CA_2^\top+\tfrac{\lambda}{\gamma} I_{\Nx}\big)^{-1}\\
&=\mathcal{E}
\big(CA_2^\top A_2+\tfrac{\lambda}{\gamma} I_{\Ns}\big)^{-1}
CA_2^\top.
\end{aligned}
\label{eq:tiltedsolve}
\end{equation}
This solution is exact for the realized covariance $C$ and reduces to Eq.~\eqref{eq:exactsolve} when $C=I_{\Ns}$. The second expression places the inverse in latent space, where we next apply the block approximation. Writing $c_i$ for the inflation of the block containing direction $i$,
\[
\Delta W_\lambda \;\approx\; \mathcal{E}\; \diag\!\left( \frac{\gamma c_i}{c_i+\lambda} \right) A_2^\top ,
\]
the same correction-at-reduced-gain form with the gain set per block: right-multiplying by $A_2$ and using Eq.~\eqref{eq:gram} once more, $\Delta W_\lambda A_2 \approx \mathcal{E}\, \diag(p_i)$ with the per-block gains of Eq.~\eqref{eq:blockgains} in the main text. The loss formulas hold with these block gains: the task-2 contraction is blockwise as in Appendix~\ref{app:losses}, and for retention the cross-overlap computation reads
\[
\Delta W_\lambda A_1 \;\approx\; \mathcal{E}\; \diag\!\left( \frac{\gamma c_i}{c_i+\lambda} \right) \big(A_2^\top A_1\big)
\;\approx\; \mathcal{E}\; \diag\big(\rho_i\, p_i\big) ,
\]
Here we identify the reweighted gain on direction $i$ as
\[
p_i:=\frac{c_i}{c_i+\lambda}.
\]
Setting $c_i=1$ recovers the uniform-sampling gain $p=1/(1+\lambda)$. Reweighting therefore preserves the form of the task-1 residual, $\mathcal{E}\diag(\rho_i p_i)$, while changing the gain according to the covariance inflation $c_i$ of each direction.
A block-uniform inflation $c_s=c_p=c$ gives $p=1/(1+\lambda/c)$ on both blocks, recovering the uniform-sampling solution at penalty $\lambda/c$. Thus a common inflation only reparameterizes the trade-off curve; changes to the curve depend on the ratio $c_p/c_s$, which determines the comparison in Appendix~\ref{app:gap}.

\subsection{The sign and magnitude of the retention gap}
\label{app:gap}
Here we compare the trade-off curve of a score with that of uniform sampling: we determine the sign of the gap $G$ defined in the main text Section~4 and then compute its magnitude at leading order.

\begin{proposition}[Ordering of the trade-off curves]
\label{prop:gap}
Fix a task pair and a sampling scheme with block inflations $c_s, c_p > 0$. If $\alpha \rho_a^2 \eta_s > 0$, then at every interior point of the trade-off curves, at matched task-2 loss,
\[
\operatorname{sign} G \;=\; \operatorname{sign}(c_p - c_s) ,
\]
with no expansion in $c_p - c_s$. If $\alpha \rho_a^2 \eta_s = 0$, both retention losses vanish identically and $G \equiv 0$.
\end{proposition}

\begin{proof}
The degenerate case follows from Eq.~\eqref{eq:lossesgen}, so assume $\alpha\rho_a^2\eta_s>0$. Since $\mathcal{L}_1=\alpha\rho_a^2\eta_s p_s^2$, matching retention fixes the shared gain $p_s$. We therefore eliminate $\lambda$ and compare task-2 losses at fixed $p_s$.

From Eq.~\eqref{eq:blockgains}, the penalty corresponding to a shared gain $p_s$ is $\lambda = c_s (1 - p_s) / p_s$; substituting into $1 - p_p = \lambda / (c_p + \lambda)$
and multiplying numerator and denominator by $p_s$ gives
\begin{equation}
1 - p_p \;=\; \frac{c_s\,(1 - p_s)}{\,c_p\, p_s + c_s\,(1 - p_s)\,} .
\label{eq:vform}
\end{equation}
Uniform sampling is the case $c_s = c_p$, for which $1 - p_p = 1 - p_s$: both blocks are learned at the same rate. Whether Eq.~\eqref{eq:vform} lies above or below $1 - p_s$ is decided by comparing its denominator with $c_s$, using the identity
\begin{equation}
c_p\, p_s + c_s\,(1 - p_s) - c_s \;=\; (c_p - c_s)\, p_s .
\label{eq:signid}
\end{equation}
For $p_s \in (0, 1)$ the factor $p_s$ is positive, so the denominator exceeds $c_s$ exactly when $c_p > c_s$: the score's specific residual is smaller than uniform sampling's precisely when $c_p > c_s$, at every interior $p_s$ for arbitrary positive $c_s,c_p$. At $p_s \in \{0, 1\}$ the two residuals coincide, so the curves share their endpoints.

Next we compare the losses at matched retention. At equal $p_s$, the two values of $\mathcal{L}_1$ are equal and the shared contributions to $\mathcal{L}_2$ are identical, so the difference comes from the specific block alone:
\[
\mathcal{L}_2^{\mathrm{score}} - \mathcal{L}_2^{\mathrm{unif}} \,\Big|_{\text{equal } \mathcal{L}_1}
\;=\; (1 - \alpha) \left[ \left( \frac{c_s\,(1 - p_s)}{c_p\, p_s + c_s\,(1 - p_s)} \right)^{\!2} - \,(1 - p_s)^2 \right] ,
\]
which is negative exactly when $c_p > c_s$ by Eq.~\eqref{eq:signid}. The score's curve therefore lies strictly on one side of uniform sampling's in the interior and meets it only at the shared endpoints.

Along either curve, increasing $p_s$ decreases $\mathcal{L}_2$ and increases $\mathcal{L}_1$. Thus, when $c_p>c_s$, the score achieves any interior task-2 loss with a smaller shared gain than uniform sampling, and hence less forgetting. The reverse holds when $c_p<c_s$, while equal inflations give identical curves. Therefore, at matched $\mathcal{L}_2$,
\[
\operatorname{sign}G
=\operatorname{sign}\big(\mathcal{L}_1^{\mathrm{unif}}-\mathcal{L}_1^{\mathrm{score}}\big)
=\operatorname{sign}(c_p-c_s).
\]
\end{proof}

\paragraph{Gap magnitude at leading order.}
The proposition determines the sign of $G$ for arbitrary block inflations. We now compute its leading-order magnitude under score-proportional reweighting, working within the same block approximation. Let $p_s\in(0,1)$ denote the uniform-sampling gain at the matched task-2 loss, and write the score's shared gain as $p_s-\delta$. Then
\[
G=\alpha\rho_a^2\eta_s\big[p_s^2-(p_s-\delta)^2\big].
\]
To determine $\delta$, we equate the task-2 losses using Eqs.~\eqref{eq:lossesgen} and~\eqref{eq:vform}:
\begin{equation}
\alpha\eta_s(1-p_s+\delta)^2
+(1-\alpha)
\left(
\frac{c_s(1-p_s+\delta)}
{c_p(p_s-\delta)+c_s(1-p_s+\delta)}
\right)^2
=(\alpha\eta_s+1-\alpha)(1-p_s)^2.
\label{eq:match}
\end{equation}

Define the relative difference between block inflations as
\[
\varepsilon:=\frac{c_p-c_s}{c_s}
=\frac{2(m_p-m_s)}{\Ns\bar m+2m_s},
\qquad
\bar m:=\alpha m_s+(1-\alpha)m_p.
\]
Under reweighting, $\varepsilon=O(\Ns^{-1})$. When $\varepsilon=0$, the curves coincide and $\delta=0$, so we expand with $\delta=O(\varepsilon)$. Dividing the specific-block residual in Eq.~\eqref{eq:match} by $c_s$ gives
\[
\frac{1-p_s+\delta}{1+\varepsilon(p_s-\delta)}
=(1-p_s+\delta)(1-\varepsilon p_s)+O(\varepsilon^2).
\]
Substituting this expression into Eq.~\eqref{eq:match}, expanding the squares, and cancelling the common zeroth-order term yields
\[
0=
2(\alpha\eta_s+1-\alpha)(1-p_s)\delta
-2(1-\alpha)\varepsilon p_s(1-p_s)^2
+O(\varepsilon^2).
\]
Thus, at a fixed interior gain $p_s$,
\[
\delta=
\frac{(1-\alpha)p_s(1-p_s)}
{\alpha\eta_s+1-\alpha}\,\varepsilon
+O(\varepsilon^2).
\]
For $\varepsilon>0$, stronger task-specific learning therefore allows a smaller shared gain at the same task-2 loss.

Substituting into the retention gap gives
\[
\begin{aligned}
G
&=\alpha\rho_a^2\eta_s(2p_s\delta-\delta^2)\\
&=\frac{2\alpha(1-\alpha)\rho_a^2\eta_s}
{\alpha\eta_s+1-\alpha}
(1-p_s)p_s^2\,\varepsilon
+O(\varepsilon^2).
\end{aligned}
\]
Finally, using
$\varepsilon=2(m_p-m_s)/(\Ns\bar m)+O(\Ns^{-2})$,
\begin{equation}
G=
\underbrace{
\frac{4\alpha(1-\alpha)\rho_a^2\eta_s}
{\alpha\eta_s+1-\alpha}
}_{\text{task pair}}
\;
\underbrace{(1-p_s)p_s^2}_{\text{gain}}
\;
\underbrace{
\frac{m_p-m_s}{\Ns\bar m}
}_{\text{score}}
+O(\Ns^{-2}).
\label{eq:gapmag}
\end{equation}
The remainder describes the reweighting expansion within the block approximation.

\paragraph{Classification of the two scores.} By Eq.~\eqref{eq:extravar} the inflations share the positive normalizer $\tr(M)$, so $\operatorname{sign}(c_p - c_s) = \operatorname{sign}(m_p - m_s)$, and the Proposition classifies the scores through their block weights alone: novelty has $m_s < m_p$ whenever $\rho_a > 0$, so $G_{\mathrm{nov}} > 0$ for every task pair, while residual has $\operatorname{sign}(m_p - m_s) = \operatorname{sign}(1 - \eta_s) = \operatorname{sign}(\rho_b - \rho_a/2)$, the boundary stated in the main text. This sign result holds within the block approximation for arbitrary positive $c_s$ and $c_p$.

\subsection{Finite sample size}
\label{app:finiten}

The theory is stated in the infinite-sample limit, where the student solves against the second moment of its sampling distribution. For finite sample size with $n$ task-2 samples, the population second moment is replaced by its empirical counterpart. Under score-proportional reweighting, $ \hat C = \frac{\sum_i \sigma_i \sv_i\sv_i^\top}{\sum_i \sigma_i}$, while under hard selection the covariance is computed over the retained samples.  Finite sampling therefore introduces fluctuations around the population covariance considered in the theory.

\begin{figure}[h!]
    \centering
    \includegraphics[width=0.45\textwidth]{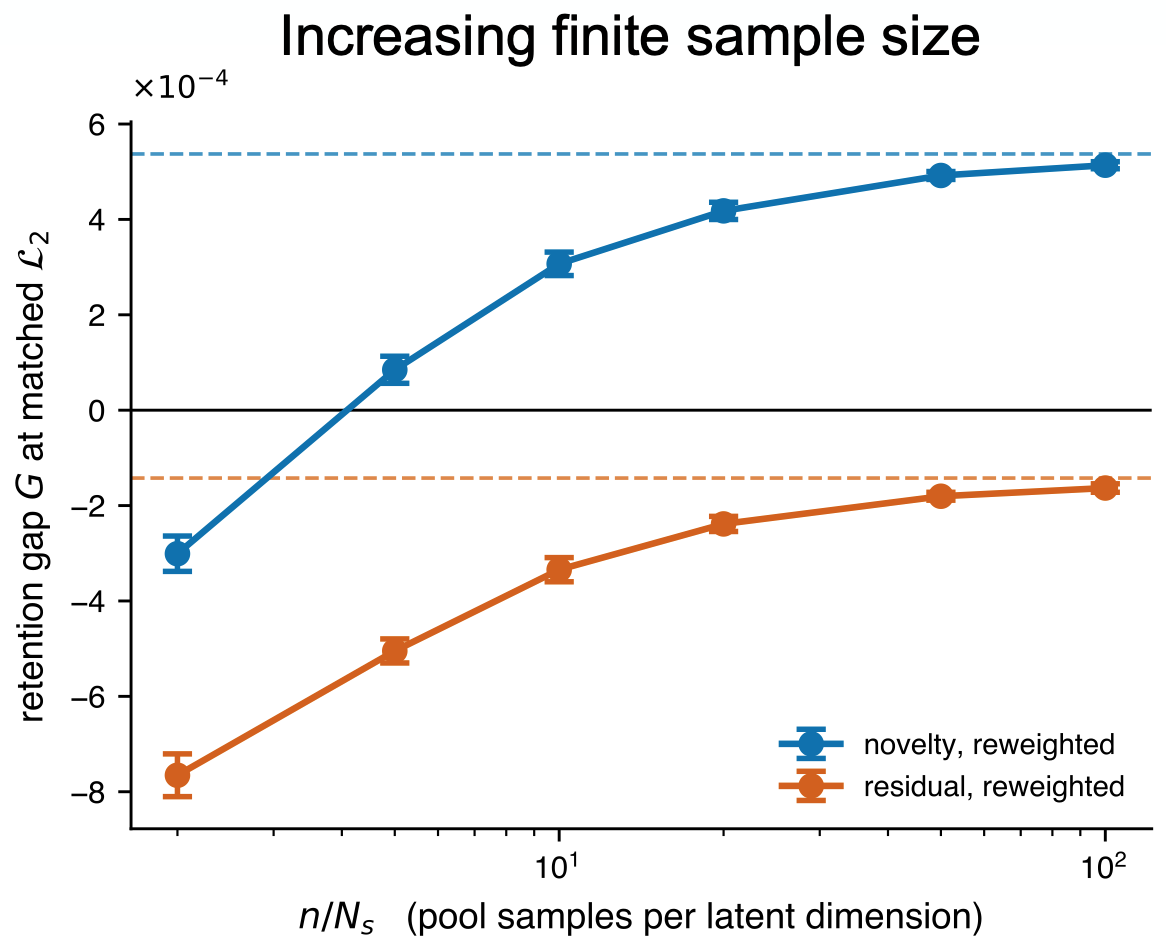}
    \caption{Retention gap at matched task-2 loss (evaluated at $p_s = 2/3$) between score-based reweighting and uniform sampling on the same pool of $n$ samples, against samples per latent dimension $n/\Ns$ (mean $\pm 95\%$ CI) over pools; $\alpha = 0.5$, $\rho_a = 0.8$, $\rho_b = 0.2$, $\Ns = 200$, $\gamma = 0.05$. Dashed lines: infinite-sample values. The gap carries the predicted sign from moderate $n/\Ns$ and converges to the theory.}
    \label{fig:finiten}
\end{figure}

Fig.~\ref{fig:finiten} shows that, for the task pair tested, the finite-sample retention gaps approach their population values as $n/\Ns$ increases, recovering the predicted score ordering.

\subsection{Residual scoring beyond the large-output regime}
\label{app:residual_finite_Ny}

The block approximation for residual scoring assumes $\Ny \gg \Ns$. To examine sensitivity to this assumption, we retain the realized residual score matrix $R=\mathcal{E}^\top\mathcal{E}$ rather than replacing it by its block mean. We keep the isotropic feature-Gram approximation used in the main analysis and compute the reweighted solution using the exact covariance
\[
C = I_{\Ns} + \frac{2R}{\tr(R)}.
\]
We fix $\Ns=20$ and $\alpha=1/2$, vary $\Ny$, and evaluate the retention gap $G$ at matched task-2 loss $\mathcal{L}_2$, using the uniform-sampling gain $p_s=p_p=2/3$ as the reference.

\begin{figure}[t]
    \centering
    \includegraphics[width=.9\textwidth]{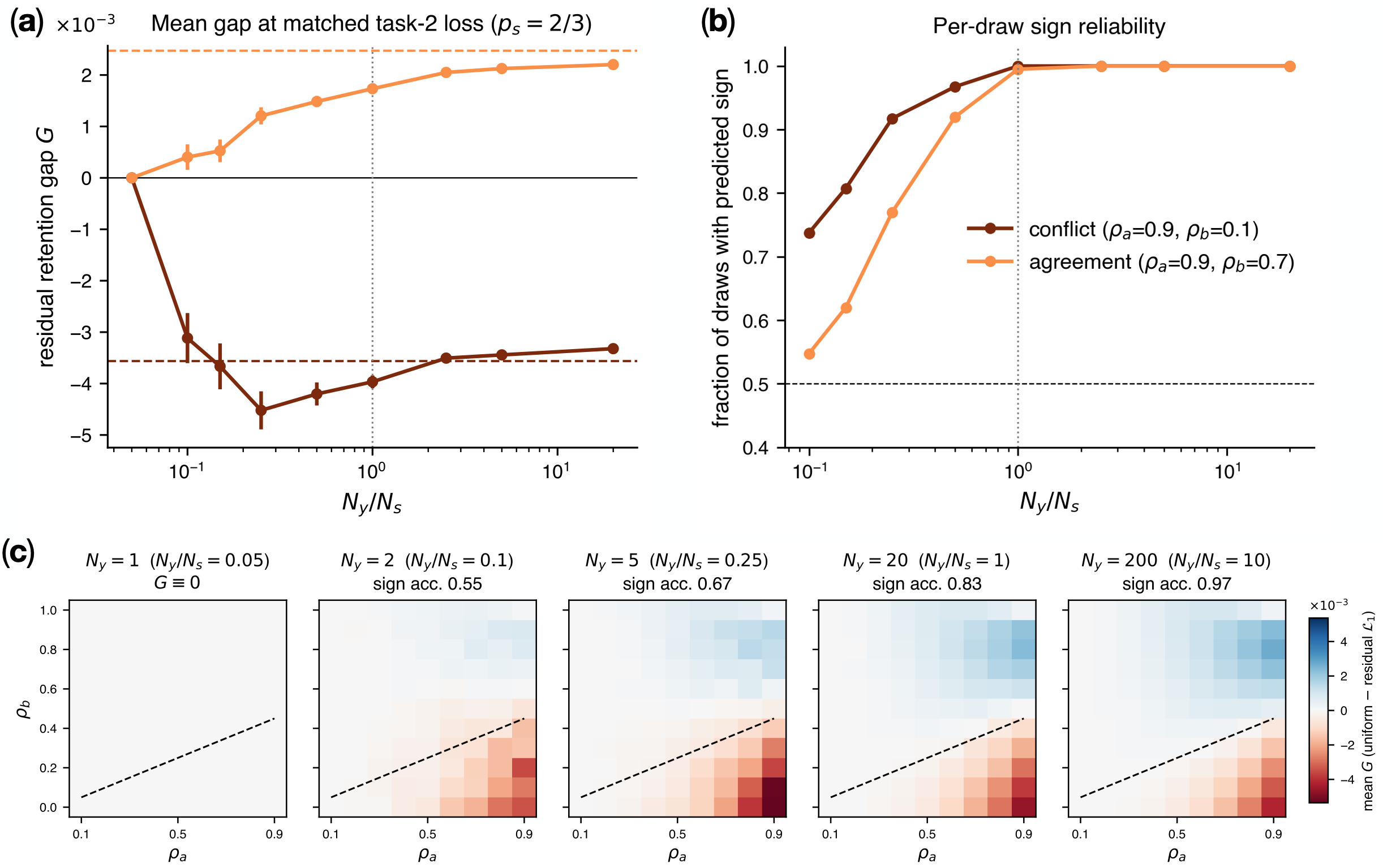}
    \caption{Residual scoring at small output dimension, using the realized score matrix $R$ with $\Ns=20$ and $\alpha=1/2$. \textbf{(a)} Mean retention gap $G$ at matched task-2 loss, referenced to uniform gain $p_s=p_p=2/3$, for a conflict pair $(\rho_a,\rho_b)=(0.9,0.1)$ and an agreement pair $(0.9,0.7)$. Error bars show 95\% CIs over 400 realizations. Horizontal colored dashed lines show the leading-order reweighting prediction of Eq.~\eqref{eq:gapmag}. \textbf{(b)} Fraction of realizations whose gap has the sign predicted by the block approximation. The horizontal dashed line marks chance level; $\Ny=1$ is excluded because its population gap is zero. Vertical dotted lines in (a,b) mark $\Ny=\Ns$. \textbf{(c)} Mean reweighting gap across the task-similarity plane for $\Ny\in\{1,2,5,20,200\}$, using 100 realizations per cell. Dashed lines mark $\rho_b=\rho_a/2$; panel titles report per-realization sign accuracy averaged over off-boundary cells. Positive gaps indicate better retention than uniform sampling.}
    \label{fig:residual_finite_Ny}
\end{figure}

For the representative conflict and agreement pairs, the mean gap retains the predicted sign at all tested output dimensions $\Ny\geq2$, although its magnitude varies with $\Ny$ (Fig.~\ref{fig:residual_finite_Ny}a). The fraction of individual realizations with the predicted sign increases with output dimension (Fig.~\ref{fig:residual_finite_Ny}b). Across the task-similarity plane, the mean gaps recover the broad conflict--agreement pattern even at small $\Ny$, while showing deviations from the block prediction near the theoretical boundary (Fig.~\ref{fig:residual_finite_Ny}c). These results support the qualitative interpretation of residual scoring beyond the large-output regime.

\subsection{Simulation details}
\label{app:sim}

\begin{table}[h]
\centering
\begin{tabular}{lcc}
\toprule
& Fig.~2 (b-d) & Fig.~3 \\
\midrule
Latent dim.\ $N_s$                         & $8$    & $50$  \\
Shared latent dims.\ $d = \alpha N_s$ ($\alpha = 0.5$) & $4$ & $25$ \\
Feature dim.\ $N_x$                        & $4000$ & $2000$ \\
Target dim.\ $N_y$                         & $256$  & $120$ \\
$\gamma = N_s / N_x$                       & $0.002$ & $0.025$ \\
\bottomrule
\end{tabular}
\caption{Model dimensions used in the simulations.}
\end{table}

We use pools of $2$-$3\times10^5$ latent samples and implement score-proportional reweighting by weighted resampling or direct weighting. Sweeping $\lambda$ traces the stability-plasticity trade-off, with losses evaluated analytically. Figure~\ref{fig:theory}b-d shows means over 32 independent seeds, with standard errors smaller than the markers.

For Fig.~\ref{fig:hard}, we use a single draw of the task maps and a common pool of $200{,}000$ standard Gaussian latent samples. For each task pair and score, we compute the realized score matrix $M$. For each hard-selection curve, we compute $z_B$ from the specified budget and substitute $B$, $z_B$, and the realized $M$ into Eq.~\eqref{eq:sampling-covariances}. This determines the covariance directly, without fitting a parameter to the retained samples. For reweighting we use $I_{\Ns}+2M/\tr(M)$. For each covariance we average its diagonal entries over the original shared and task-specific coordinates separately to obtain $c_s$ and $c_p$. In panels (a,b) we insert the resulting $c_s,c_p$ into the block gain and loss formulas at $B=0.3$, with $\rho_a=0.9$ and $\rho_b=0.8$ (agreement) or $0.1$ (conflict). For the simulation points, we solve the task-2 update with the full empirical second moment, computed by score weighting or over the top $30\%$ of samples. We compare its retention loss with the interpolated uniform-sampling loss at the same task-2 loss.

In Fig.~\ref{fig:hard}c we evaluate the retention gap for novelty scoring across selection budgets, with $\rho_a\in\{0.3,0.5,0.7,0.9\}$ and $\rho_b=0.1$. For each task pair, all methods are matched to the task-2 loss attained by uniform sampling at gain $p_{\mathrm{unif}}=2/3$. 
Solid curves use the Gaussian covariance prediction computed from the realized $M$ and the specified $B$, inserted into the full block gain and loss equations. Simulation points use the full empirical second moment of the retained samples. The regularization strength is adjusted separately for each method and budget to reach the target task-2 loss, and $G$ is computed relative to uniform sampling at that loss. 
Horizontal dashed lines show the corresponding reweighting predictions.

\subsection{Reweighting over five sequential tasks}
\label{app:five-task}

We extend the two-task simulations to five sequential tasks to examine how novelty and residual reweighting affect retention over longer sequences. We use the dimensions and equal latent-block sizes of the two-task simulations in Fig.~\ref{fig:theory}, and compare sustained agreement, sustained conflict, and a switch in readout relationships. 

\begin{table}[ht]
\centering
\small
\begin{tabular}{@{}lccc@{}}
\toprule
Sequence & Shared-feature $\rho_a$ & Readout $\rho_b$ & Readout $\rho_b$\\
& (all pairs) & (within groups) & (between groups)\\
\midrule
(i) Agreement & $0.9$ & $0.7$ & $0.7$\\
(ii) Conflict & $0.9$ & $0.1$ & $0.1$\\
(iii) Switching & $0.9$ & $0.7$ & $0.1$\\
\bottomrule
\end{tabular}
\caption{Task-pair correlations, with groups of tasks  $\{1,2,3\}$ and $\{4,5\}$.}
\label{tab:five-task-sequences}
\end{table}

\paragraph{Joint construction of the five tasks.}
For task-$\mu\in\{1,\ldots,5\}$, inputs and targets are generated by $\xv=A_{\mu}\sv$ and $\yv^*=B_{\mu}\sv$, where $\sv\sim\mathcal N(0,I_{\Ns})$, $A_{\mu}\in\R^{\Nx\times\Ns}$, and $B_{\mu}\in\R^{\Ny\times\Ns}$. We generate the five pairs of matrices jointly so that the prescribed similarities hold for every pair of tasks, including nonconsecutive tasks. All independent Gaussian matrices introduced below have i.i.d.\ $\mathcal N(0,\Ns^{-1})$ entries.

Write $A_{\mu}=[A_{\mu,s},A_{\mu,p}]$ for the shared and task-specific feature blocks, each with $d=\Ns/2$ columns. Draw a common matrix $A^{(0)}\in\R^{\Nx\times d}$ and independent matrices $\tilde A_{\mu,s},\tilde A_{\mu,p}\in\R^{\Nx\times d}$ for each task, and set
\[
A_{\mu,s}=\sqrt{0.9}\,A^{(0)}+\sqrt{0.1}\,\tilde A_{\mu,s},
\qquad
A_{\mu,p}=\tilde A_{\mu,p}.
\]
Every pair of tasks therefore has correlation $\rho_a=0.9$ between corresponding shared feature entries, while task-specific feature blocks are independent. The common component ensures the same generating correlation for all pairs; realized finite-dimensional similarities fluctuate around it.

For sustained agreement and conflict, draw a common readout matrix $B^{(0)}\in\R^{\Ny\times\Ns}$ and independent matrices $\tilde B_{\mu}$ of the same size. Set
\[
B_{\mu}=\sqrt{\rho_b}\,B^{(0)}+\sqrt{1-\rho_b}\,\tilde B_{\mu},
\]
using $\rho_b=0.7$ for agreement and $\rho_b=0.1$ for conflict. For readout matrices, the correlations apply to entries in both latent blocks.

For switching, divide the tasks into two groups, $\{1,2,3\}$ and $\{4,5\}$. Each readout combines a component shared by all tasks, a component shared within its group, and a component unique to that task. Let $B^{(0)}$ be the common component, $B^{(1)}$ the component shared by tasks 1-3, and $B^{(2)}$ the component shared by tasks 4-5. Let $\tilde B_{\mu}$ be the individual component for task-$\mu$. These matrices are drawn independently in $\R^{\Ny\times\Ns}$, with i.i.d.\ $\mathcal N(0,\Ns^{-1})$ entries, and independently of the feature matrices. The task readouts are
\[
B_{\mu}=
\begin{cases}
\sqrt{0.1}\,B^{(0)}+\sqrt{0.6}\,B^{(1)}+\sqrt{0.3}\,\tilde B_{\mu}, & \mu=1,2,3,\\[2pt]
\sqrt{0.1}\,B^{(0)}+\sqrt{0.6}\,B^{(2)}+\sqrt{0.3}\,\tilde B_{\mu}, & \mu=4,5.
\end{cases}
\]
The squared coefficients sum to one, preserving the variance of each readout entry. Tasks within a group share $B^{(0)}$ and the same group component, giving readout correlation $0.1+0.6=0.7$. Tasks in different groups share only $B^{(0)}$, giving correlation $0.1$. Thus task-4 conflicts with tasks 1-3, while task-5 agrees with task-4 but still conflicts with tasks 1-3. Table~\ref{tab:five-task-sequences} summarizes the construction.

\paragraph{Sequential reweighting.}
All methods start from the same task-1 solution $W_1=B_1A_1^\dagger$. Before learning task-$\mu$ for $\mu\ge2$, we compute scores using the preceding model $W_{\mu-1}$ and hold the scores fixed during that task. Uniform reweighting assigns every sample score one. Residual reweighting uses
\[
\sigma_{\mathrm{res},\mu}(\xv,\yv^*)=\norm{W_{\mu-1}\xv-\yv^*}^2,
\]
where $(\xv, \yv^*)$ are sampled from task-$\mu$. 
To extend novelty to multiple past tasks, let $P_{<\mu}$ project onto the span of the columns of $A_1,\ldots,A_{\mu-1}$ and use
\[
\sigma_{\mathrm{nov},\mu}(\xv)=\norm{(I_{\Nx}-P_{<\mu})\xv}^2.
\]
Novelty therefore refers to all earlier input subspaces, while residual scores reflect each method's own learning history.

For each score, the population second moment is $C_{\mu}=\E[\sigma_{\mu}(\sv)\sv\sv^\top]/\E[\sigma_{\mu}(\sv)]$, with the score evaluated on $(A_{\mu}\sv,B_{\mu}\sv)$. We use $C_{\mu}=I_{\Ns}$ for uniform baseline and the exact Gaussian second moment for each quadratic score. The model is updated by the same regularized objective as in the two-task analysis, now anchored at $W_{\mu-1}$:
\[
W_{\mu}=\arg\min_W\left\{
\frac{\E[\sigma_{\mu}(\sv)\norm{(WA_{\mu}-B_{\mu})\sv}^2]}{\Ny\,\E[\sigma_{\mu}(\sv)]}
+\frac{\lambda}{\Ny}\Frob{W-W_{\mu-1}}^2
\right\}.
\]
Here $\lambda$ controls the penalty on changes from the preceding model. Under our feature scaling, $A_{\mu}^\top A_{\mu}\approx\gamma^{-1}I_{\Ns}$, so the reference scale for $\lambda$ is $\gamma^{-1}=\Nx/\Ns$. Thus, $\lambda$ values may appear large because they are measured relative to the input-to-latent dimension ratio $\Nx/\Ns$, which is $1/\gamma = 500$ here. For uniform reweighting, $\lambda$ determines the fraction $p=1/(1+\gamma\lambda)$ of the incoming task's prediction residual corrected during training. At the penalties we use, $\lambda=750$ permits 40\% of the full correction toward the current-task targets, while $\lambda=50$ correction is $\sim 91\%$.

Each trajectory uses one constant $\lambda$ for tasks 2-5. We generate 100 independent realizations per sequence condition.

\paragraph{Retention at matched current-task loss.}
After task-$\mu$, we evaluate losses on the original, unweighted task distributions. For an earlier task-$i$, define
\[
\mathcal L_i[W_{\mu}]=\frac{1}{\Ny}\Frob{W_{\mu}A_i-B_i}^2,
\qquad
\overline{\mathcal L}_{<\mu}[W_{\mu}]=\frac{1}{\mu-1}\sum_{i=1}^{\mu-1}\mathcal L_i[W_{\mu}].
\]
We report task-1 loss $\mathcal L_1[W_{\mu}]$ and average past-task loss $\overline{\mathcal L}_{<\mu}[W_{\mu}]$. The latter measures performance on all earlier tasks.

As in the two-task analysis, we compare retention at matched current-task loss. For each realization and stage $\mu$, we find a regularization value for each scored method that matches uniform reweighting's task-$\mu$ loss. This compares retention at equal current-task performance. Retention gaps are uniform loss minus scoring for task-1 and average past-task losses, so positive values indicate better retention.

\begin{figure}[ht]
    \centering
    \IfFileExists{Figs-re-write/supp2p75.png}{%
        \includegraphics[width=\textwidth]{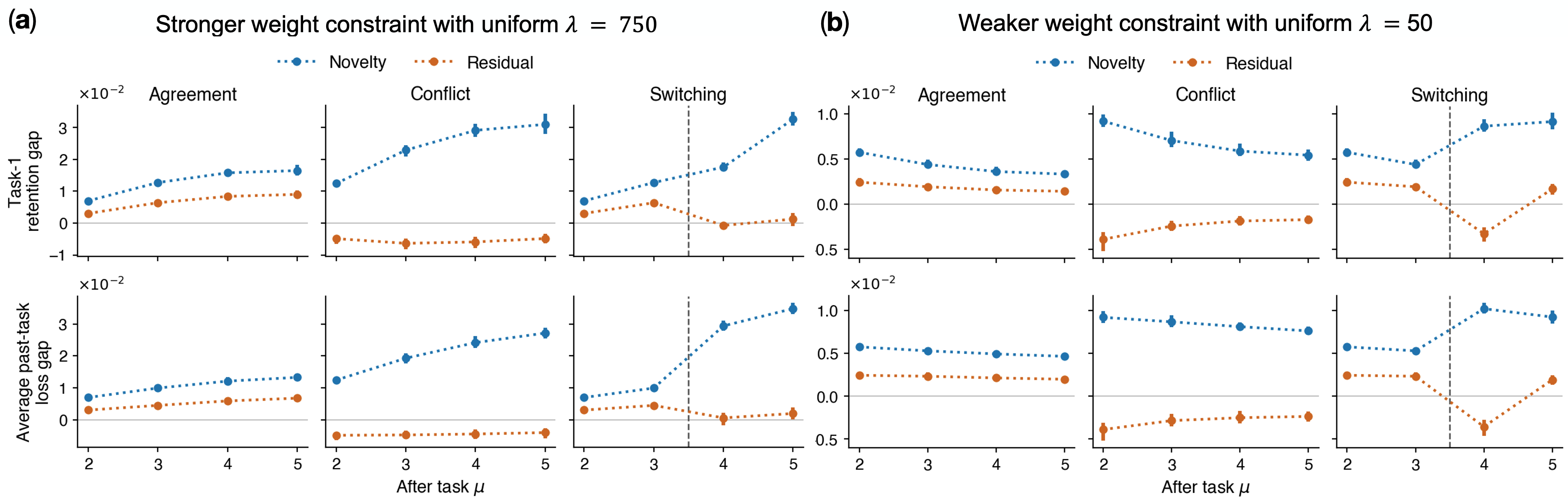}%
    }{%
        \note{Figure file: \texttt{Figs-re-write/supp2p75.png}}%
    }
    \caption{\textbf{Retention over five tasks at matched current-task loss.} The uniform baseline uses \textbf{(a)} $\lambda=750$ (stronger weight constraint) and \textbf{(b)} $\lambda=50$ (weaker weight constraint) throughout tasks 2-5. At each stage, we compare retention after matching each selection method's current-task loss to that of this baseline. Columns show agreement, conflict, and switching sequences (Table~\ref{tab:five-task-sequences}); dashed lines mark the switch before task-4. Top rows show task-1 loss gaps; bottom rows show average past-task loss gaps. 
     Markers show means across 100 paired realizations; error bars span the empirical 95\% percentiles of the paired gaps.}
    \label{fig:five-task}
\end{figure}

We use uniform-reference $\lambda=750$ for the stronger weight constraint (Fig.~\ref{fig:five-task}a) and $\lambda=50$ for the weaker constraint (Fig.~\ref{fig:five-task}b). Points show mean paired gaps across 100 realizations.

\paragraph{Results.}
At both reference values, novelty improves task-1 and average past-task retention in all three sequence conditions. Residual reweighting improves both measures under sustained agreement and worsens them under sustained conflict. In the switching sequence, residual reweighting worsens both measures at task-4 and improves them at task-5 for $\lambda=50$. At $\lambda=750$, its task-4 effect is small, and the mean retention gaps are positive at task-5. These simulations provide evidence that the agreement-conflict distinction identified in the two-task analysis \emph{persists} over longer sequences.

\section{Connections to other scoring rules and gradient projection}
\label{app:methods-connections}

Our main analysis considers two representative scoring functions for selecting task-2 data. To demonstrate how our framework extends beyond these scores, we examine additional objectives from related data-selection and continual-learning methods. For data selection, we consider uncertainty-based selection~\citep{settles2009active,wang2014new}, and gradient-based sample importance, used in Gradient-based Sample Selection (GSS) and Online Coreset Selection (OCS)~\citep{aljundi2019gradient,yoon2021online}. We formulate representative scores for these objectives in our setup, derive their induced second moments $C$, and relate them to novelty and residual scoring (Sections~\ref{app:methods-uncertainty} and~\ref{app:methods-gradnorm}). We also examine the gradient-projection mechanisms underlying Orthogonal Gradient Descent (OGD) and Gradient Projection Memory (GPM)~\citep{farajtabar2020orthogonal,saha2021gradient} and their connection to novelty scoring (Section~\ref{app:methods-projection}).

\subsection{From input-space scores to latent second moments}
\label{app:methods-scope}

We use the model and score notation of Appendices~\ref{app:model} and~\ref{app:tilt}. For a nonnegative score $\sigma(\sv)$ evaluated on the task-2 sample $(A_2\sv,B_2\sv)$ and held fixed during training, score-proportional reweighting induces the second moment
\[
C=\frac{\avg{\sigma(\sv)\sv\sv^\top}}{\avg{\sigma(\sv)}}.
\]
As derived in Appendix~\ref{app:tilted}, substituting $C$ into Eq.~\eqref{eq:tiltedsolve} gives the weight update, from which we compute task-2 loss and task-1 retention loss.

For an input-space quadratic score $\sigma(\xv)=\xv^\top Q\xv$, where $Q\in\R^{\Nx\times\Nx}$ is positive semidefinite, substituting $\xv=A_2\sv$ gives the latent score matrix $M=A_2^\top Q A_2$. Its second moment follows directly from Lemma~\ref{lem:rw}. Nonquadratic scores also enter through $C$; the squared-gradient score in Section~\ref{app:methods-gradnorm} provides an example.

\subsection{Predictive uncertainty}
\label{app:methods-uncertainty}

Uncertainty-based selection prioritizes examples whose labels the model predicts with low confidence, commonly measured by predictive entropy or least confidence in classification~\citep{settles2009active,wang2014new}. In our regression setting, we study posterior predictive variance as an uncertainty score, averaged over output dimensions.


Let $\mathcal D_1$ denote the observed task-1 input-target pairs. The fixed solution $W_1$ alone does not specify predictive uncertainty, so we introduce a distribution over weights to construct the score. Before observing task-1 data, we place independent Gaussian priors $\bm w_j\sim\mathcal N(0,\tau^2I_{\Nx})$ on the rows $\bm w_j^\top$ of $W$, where $\bm w_j\in\R^{\Nx}$. Conditioning on the noiseless task-1 observations restricts this distribution to weights that fit those observations. We then hold this posterior distribution fixed and score each task-2 input by the variance of its predicted output across these weights, before task-2 training begins.

Assume $\mathcal D_1$ contains noiseless input-target pairs whose inputs span $\col(A_1)$. Recall the task-1 input projector $P_1=A_1(A_1^\top A_1)^{-1}A_1^\top$ from Eq.~\eqref{eq:nov}. The observations determine $P_1\bm w_j$, while the orthogonal component $(I_{\Nx}-P_1)\bm w_j$ remains unconstrained and retains its prior distribution. Thus the posterior mean is $W_1$, and each row has posterior covariance
\begin{equation}
\Sigma_1:=\operatorname{Cov}(\bm w_j\mid\mathcal D_1)
=\tau^2(I_{\Nx}-P_1).
\label{eq:methods-past-posterior}
\end{equation}

For a fixed task-2 input $\xv$, the variance below is over these posterior weights. Since $\bm w_j^\top\xv$ is a linear combination of the weight components, its variance is
\[
\operatorname{Var}(\bm w_j^\top\xv\mid\mathcal D_1)
=\sum_{k,l=1}^{\Nx}x_kx_l\operatorname{Cov}(w_{j,k},w_{j,l}\mid\mathcal D_1)
=\xv^\top\Sigma_1\xv,
\]
where $x_k$ and $w_{j,k}$ denote the $k$-th components of $\xv$ and $\bm w_j$, 
and $[\Sigma_1]_{kl} = \text{Cov} (w_{jk},w_{j,l}\mid\mathcal D_1)$. 
Averaging over output dimensions and substituting the task-2 input $\xv=A_2\sv$ gives
\begin{equation}
\begin{aligned}
\sigma_{\mathrm{unc}}(\xv)
&:=\frac{1}{\Ny}\sum_{j=1}^{\Ny}
\operatorname{Var}(\bm w_j^\top\xv\mid\mathcal D_1)\\
&=\xv^\top\Sigma_1\xv
=(A_2\sv)^\top\Sigma_1(A_2\sv)\\
&=\sv^\top A_2^\top\Sigma_1A_2\sv.
\end{aligned}
\label{eq:methods-uncertainty-score}
\end{equation}
The score is quadratic. For a nonzero score, Lemma~\ref{lem:rw} therefore gives its reweighted second moment:
\[
C_{\mathrm{unc}}
=I_{\Ns}+\frac{2A_2^\top\Sigma_1A_2}{\tr(A_2^\top\Sigma_1A_2)}.
\]

Substituting the explicit covariance in Eq.~\eqref{eq:methods-past-posterior} into Eq.~\eqref{eq:methods-uncertainty-score} gives
\[
\sigma_{\mathrm{unc}}(\xv)
=\tau^2\norm{(I_{\Nx}-P_1)\xv}^2
=\tau^2\sigma_{\mathrm{nov}}(\xv).
\]
Here $C_{\mathrm{nov}}$ denotes the second moment induced by novelty reweighting. The constant cancels under normalized reweighting, so $C_{\mathrm{unc}}=C_{\mathrm{nov}}$ under these assumptions.

\subsection{Squared gradient norm}
\label{app:methods-gradnorm}

GSS (Gradient-based Sample Selection) and OCS (Online Coreset Selection) use gradient diversity and alignment to evaluate examples~\citep{aljundi2019gradient,yoon2021online}. Here we use squared gradient magnitude as a scoring function, motivated by gradient-norm importance sampling~\citep{katharopoulos2018not}. Define the per-sample squared loss as $\ell(W;\xv,\yv^*)=\tfrac12\norm{W\xv-\yv^*}^2$. Its gradient at $W_1$ on a task-2 sample is
\begin{equation}
\left.\nabla_W\ell\right|_{W=W_1}
=(W_1\xv-\yv^*)\xv^\top
=-\mathcal E\sv(A_2\sv)^\top,
\label{eq:methods-gradient}
\end{equation}
where $\mathcal{E}$ is defined in Eq. \ref{eq:Edef}. 
The squared-gradient score is
\begin{equation}
\begin{aligned}
\sigma_{\mathrm{grad}^2}(\sv)
&:=\Frob{\left.\nabla_W\ell\right|_{W=W_1}}^2\\
&=\norm{\mathcal E\sv}^2\norm{A_2\sv}^2
=(\sv^\top R\sv)(\sv^\top A_2^\top A_2\sv).
\end{aligned}
\label{eq:methods-grad-score}
\end{equation}

Although this score is not quadratic, its effect on learning can still be studied through its induced second moment $C$. Equation~\eqref{eq:methods-grad-score} shows that it is the residual score multiplied by the squared input norm $\norm{A_2\sv}^2$. It therefore combines residual magnitude with input magnitude; for inputs of equal norm, it is proportional to residual scoring. In our Gaussian setting, input norms vary across samples, but their relative fluctuations decrease with increasing latent dimension under the feature-Gram approximation in Eq.~\eqref{eq:gram}.

\subsection{Gradient projection and the geometry of novelty}
\label{app:methods-projection}

OGD (Orthogonal Gradient Descent) projects updates to preserve past-task outputs, while GPM (Gradient Projection Memory) estimates protected subspaces from layer activations~\citep{farajtabar2020orthogonal,saha2021gradient}. In the linear setting, the counterpart is to project updates away from $\col(A_1)$. To compare with our scores, we evaluate the gradient at $W_1$, before task-2 training. Using Eq.~\eqref{eq:methods-gradient}, the projected gradient is
\[
\left.\nabla_W\ell\right|_{W=W_1}(I_{\Nx}-P_1)
=(W_1\xv-\yv^*)\big((I_{\Nx}-P_1)\xv\big)^\top.
\]
Because $(I_{\Nx}-P_1)A_1=0$, every such projected update leaves task-1 predictions unchanged. To connect projection to our scores, we compute the squared Frobenius norm of the gradient component that remains after projection:
\[
\begin{aligned}
\Frob{\left.\nabla_W\ell\right|_{W=W_1}(I_{\Nx}-P_1)}^2
&=\norm{W_1\xv-\yv^*}^2\norm{(I_{\Nx}-P_1)\xv}^2\\
&=\sigma_{\mathrm{res}}(\xv,\yv^*)\,\sigma_{\mathrm{nov}}(\xv).
\end{aligned}
\]
Thus, at the start of task-2 training, the squared norm of the projected gradient is the product of the residual and novelty scores. Novelty selection prioritizes examples with larger components outside the task-1 input subspace while projection directly removes the interfering update component. For a given learning rate, the squared norm of the per sample gradient descent update of orthogonal projection is proportional to this product.

\section{Covariance under hard selection}
\label{app:family}

Appendix~\ref{app:tilt} derived the reweighted covariance $C^{\mathrm{rw}}=I_{\Ns}+2M/\tr(M)$ for the quadratic score $\sigma(\sv)=\sv^\top M\sv$, with $M=\Sigma_\perp$ for novelty and $M=R$ for residual scoring. In this appendix, we derive the covariance approximation in Eq.~\eqref{eq:sampling-covariances} for samples retained by hard selection. We then compare the shared and task-specific variances with those obtained under reweighting.

\paragraph{Covariance of the retained samples.}
The quadratic training objective depends on the sampling distribution through the latent second moment (Appendix~\ref{app:tilt}). To compute this moment under hard selection, choose $\tau_B$ so that a fraction $B\in(0,1)$ of latent samples have score $\sigma(\sv)>\tau_B$. The vectors $\sv$ and $-\sv$ have the same Gaussian density and the same quadratic score, so the retained samples have mean zero. Their covariance is therefore their second moment,
\[
C^{\mathrm{sel}}
=\avg{\sv\sv^\top\mid\sigma>\tau_B}
=\frac{\displaystyle\int d\sv\,\varphi_{\Ns}(\sv)\,
          \mathbf 1\{\sigma(\sv)>\tau_B\}\,\sv\sv^\top}
       {\displaystyle\int d\sv\,\varphi_{\Ns}(\sv)\,
          \mathbf 1\{\sigma(\sv)>\tau_B\}},
\]
where $\varphi_{\Ns}$ is the standard Gaussian density of $\sv$. The indicator restricts the numerator to retained samples. The denominator integrates their probability mass, $\Pr(\sigma>\tau_B)=B$, so dividing by $B$ gives the average over those samples.

To see how selection changes the variance in each score direction, write $M=V_M\diag(m_1,\ldots,m_{\Ns})V_M^\top$, where $m_i\geq 0$ are the score eigenvalues. In the coordinates $\bm t=V_M^\top\sv$, the score is
\[
\sigma(\sv)=\sum_{k=1}^{\Ns}m_k t_k^2 .
\]
Because $V_M$ is orthogonal, the rotated coordinates $t_k$ remain independent standard normals before selection. Replacing $t_i$ by $-t_i$ leaves the density and the score unchanged. For $j\ne i$, the product $t_i t_j$ then changes sign, so its average over retained samples is zero. It follows that the selected covariance in the score eigenbasis has the diagonal form
\[
V_M^\top C^{\mathrm{sel}}V_M
=\avg{\bm t\bm t^\top\mid\sigma>\tau_B}
=\diag(c_1^{\mathrm{sel}},\ldots,c_{\Ns}^{\mathrm{sel}}).
\]
Each diagonal entry is the mean squared coordinate among retained samples,
\[
c_i^{\mathrm{sel}}
=\avg{t_i^2\mid\sigma>\tau_B}
=\frac{\avg{t_i^2\,\mathbf 1\{\sigma>\tau_B\}}}
       {\Pr(\sigma>\tau_B)} .
\]
The rotation from $\sv$ to $\bm t$ preserves the score and its probability law, so the denominator is the same retained fraction $B$ as in the integral over $\sv$. To evaluate the numerator, we need both the cutoff that selects this fraction and the mean of $t_i^2$ at scores above it.

\paragraph{Gaussian approximation.}
We approximate the joint distribution of $(t_i^2,\sigma)$ by a Gaussian with the same means, variances, and covariance. These moments follow from the independent standard normal coordinates. Each $t_i^2$ has a $\chi^2_1$ distribution, with $\avg{t_i^2}=1$ and $\operatorname{Var}(t_i^2)=2$. Since $\sigma=\sum_k m_k t_k^2$,
\[
\avg{\sigma}=\sum_k m_k=\tr(M),\qquad
\operatorname{Var}(\sigma)=2\sum_k m_k^2=2\tr(M^2),\qquad
\operatorname{Cov}(t_i^2,\sigma)
=m_i\operatorname{Var}(t_i^2)=2m_i .
\]
Throughout this derivation, $\approx$ denotes the use of this joint Gaussian approximation. 

\paragraph{Denominator and cutoff.}
The denominator is $B$ by the definition of hard selection. We use the Gaussian score marginal to find the cutoff corresponding to that budget. Write $\varphi$ for the standard normal density and $\Phi_c(z)=\Pr(Z>z)$ for $Z\sim\mathcal N(0,1)$. At the true cutoff $\tau_B$, the Gaussian approximation gives
\[
B=\Pr(\sigma>\tau_B)
\approx \Phi_c\!\left(\frac{\tau_B-\avg{\sigma}}{\sqrt{\operatorname{Var}(\sigma)}}\right).
\]
Within the Gaussian model, retaining the same fraction $B$ therefore means using the standardized cutoff $z_B$ defined by $\Phi_c(z_B)=B$. In the original score units this gives
\begin{equation}
\tau_B\approx\avg{\sigma}+\sqrt{\operatorname{Var}(\sigma)}\,z_B .
\label{eq:tauB}
\end{equation}

\paragraph{Numerator.}
Gaussian regression gives the mean of $t_i^2$ conditional on the score $\sigma$,
\[
\begin{aligned}
\avg{t_i^2\mid\sigma}
&\approx \avg{t_i^2}
+\frac{\operatorname{Cov}(t_i^2,\sigma)}{\operatorname{Var}(\sigma)}
 (\sigma-\avg{\sigma})\\
&=1+\frac{2m_i}{\operatorname{Var}(\sigma)}(\sigma-\avg{\sigma}).
\end{aligned}
\]
To obtain the numerator, we integrate the conditional mean $\avg{t_i^2\mid\sigma}$ against the score density $p_\sigma$ above the cutoff. Under the Gaussian approximation, the standardized score $z=(\sigma-\avg{\sigma})/\sqrt{\operatorname{Var}(\sigma)}$ has density $\varphi(z)$, and the cutoff for retaining fraction $B$ is $z_B$. Substituting the conditional mean derived above gives
\[
\begin{aligned}
\avg{t_i^2\,\mathbf 1\{\sigma>\tau_B\}}
&=\avg{\avg{t_i^2\mid\sigma}\,\mathbf 1\{\sigma>\tau_B\}}\\
&=\int_{\tau_B}^{\infty}\avg{t_i^2\mid\sigma}\,p_\sigma(\sigma)\,d\sigma \\
&\approx \int_{z_B}^{\infty}
 \left(1+\frac{2m_i}{\sqrt{\operatorname{Var}(\sigma)}}z\right)\varphi(z)\,dz\\
&=B+\frac{2m_i}{\sqrt{\operatorname{Var}(\sigma)}}\varphi(z_B).
\end{aligned}
\]
The constant term integrates to $\Phi_c(z_B)=B$. For the linear term, $\varphi'(z)=-z\varphi(z)$ gives $\int_{z_B}^{\infty}z\varphi(z)\,dz=\varphi(z_B)$. Dividing the numerator by the retained fraction $B$ and subtracting the unit variance before selection gives the excess variance
\begin{equation}
c_i^{\mathrm{sel}}-1\approx
\frac{2m_i}{\sqrt{2\tr(M^2)}}\,\frac{\varphi(z_B)}{B}.
\label{eq:selected-directional-variance}
\end{equation}
The factor $H(z_B):=\varphi(z_B)/B=\avg{Z\mid Z>z_B}$ is common to every direction. Rotating back to the original coordinates gives Eq.~\eqref{eq:sampling-covariances},
\begin{equation}
C^{\mathrm{sel}}-I_{\Ns}
=V_M\diag(c_1^{\mathrm{sel}}-1,\ldots,c_{\Ns}^{\mathrm{sel}}-1)V_M^\top
\approx \frac{2H(z_B)}{\sqrt{2\tr(M^2)}}M .
\label{eq:selected-covariance}
\end{equation}

\paragraph{Ordering and strength.}
In the block model of Eq.~\eqref{eq:Mblocks}, subtracting the shared variance from the task-specific variance in Eq.~\eqref{eq:selected-covariance} gives
\[
c_p^{\mathrm{sel}}-c_s^{\mathrm{sel}}
\approx \frac{2H(z_B)}{\sqrt{2\tr(M^2)}}(m_p-m_s).
\]
The coefficient is positive, as is the reweighting coefficient $2/\tr(M)$. The Gaussian approximation therefore gives the same block ordering as reweighting and, by Eq.~\eqref{eq:gap-sign}, the same sign of the retention gap relative to uniform sampling at interior matched task-2 losses for nondegenerate task pairs. Their ratio gives the relative strength of hard selection,
\[
\frac{2H(z_B)/\sqrt{2\tr(M^2)}}{2/\tr(M)}
=H(z_B)\frac{\tr(M)}{\sqrt{2\tr(M^2)}}.
\]
As $\Ns$ grows, with block fractions and the score weights $m_s$ and $m_p$ fixed, both $\tr(M)$ and $\tr(M^2)$ grow linearly with $\Ns$. At a fixed, non-extreme budget, $H(z_B)$ is constant, so the Gaussian approximation gives a variance increase $\Theta(\sqrt{\Ns})$ times that under reweighting in each block with nonzero weight.

\section{Experimental details: the task-conflict regime (CIFAR-100)}
\label{app:exp1}
 
\subsection{Theory-to-experiment mapping}
\label{app:exp1-mapping}

Each image is mapped once to $\phi(\xv)\in\R^{768}$ by a frozen ViT-B/16 pretrained on ImageNet~\citep{dosovitskiy2020image,steiner2021train}. The frozen backbone plays the role of the fixed feature map $A_\mu$. Both tasks share a single 5-output head $W\in\R^{5\times768}$, and each task pair consists of two disjoint sets of five CIFAR-100 fine classes drawn uniformly at random. We use the official CIFAR-100 split, giving 2500 training and 500 test images per task. All model fitting, score computation, and sample selection use the training split only; the reported $\epsilon_1$ and $\epsilon_2$ are test MSE.

We approximate $\col(A_\mu)$ by the top-$k$ PCA subspace of each task's features. For task-1, let $V_1\in\R^{768\times k}$ denote this basis and $P_\perp=I-V_1V_1^\top$. We use a task-subspace rank of (k=20), which retains approximately 96.1\% held-out accuracy on five-class CIFAR-100 classification, compared with 96.8\% using the full feature representation, averaged over 100 task draws.

\paragraph{Estimation of $\rho_a$ and $\rho_b$.}
To estimate feature similarity, we use the canonical correlations between the two tasks' rank-$k$ PCA subspaces. In the structured model, these concentrate near $\rho_a$ along shared directions and near zero otherwise (Eq.~\eqref{eq:crossgram}). We therefore estimate $\hat\rho_a$ by averaging canonical correlations above $0.3$, excluding the lower tail of the spectrum associated approximately with task-specific directions. The cutoff was chosen empirically in preliminary CIFAR-100 analyses, where it retained roughly half of the canonical modes.

Readout similarity is estimated from independently fitted task heads as
\begin{equation}
\hat\rho_b
=
\frac{1}{\sqrt{\alpha}}\,
\frac{\tr\!\left(V_1^\top W_1^\top W_2V_1\right)}
{\Frob{W_1V_1}\,\Frob{W_2V_1}}.
\end{equation}
The ratio is the cosine similarity of the two readouts restricted to the task-1 subspace. Under the leading-order structured-model approximation, this cosine equals $\sqrt{\alpha}\rho_b$, so the prefactor corrects for the shared fraction. We use the equal-block convention $\alpha=1/2$, consistent with the main-text model. Both similarity estimates are computed before sample selection.

We evaluate the estimators on simulated task pairs from our theoretical model with $\alpha=1/2$, additionally adding isotropic Gaussian noise to the features to test sensitivity to deviations from the idealized setting. The noise standard deviation ranges over $\{0,0.1,0.3,0.5,1\}$ relative to the unit signal scale, with zero recovering the original setup.

\begin{figure}[h!]
    \centering
    \includegraphics[width=.55\textwidth]{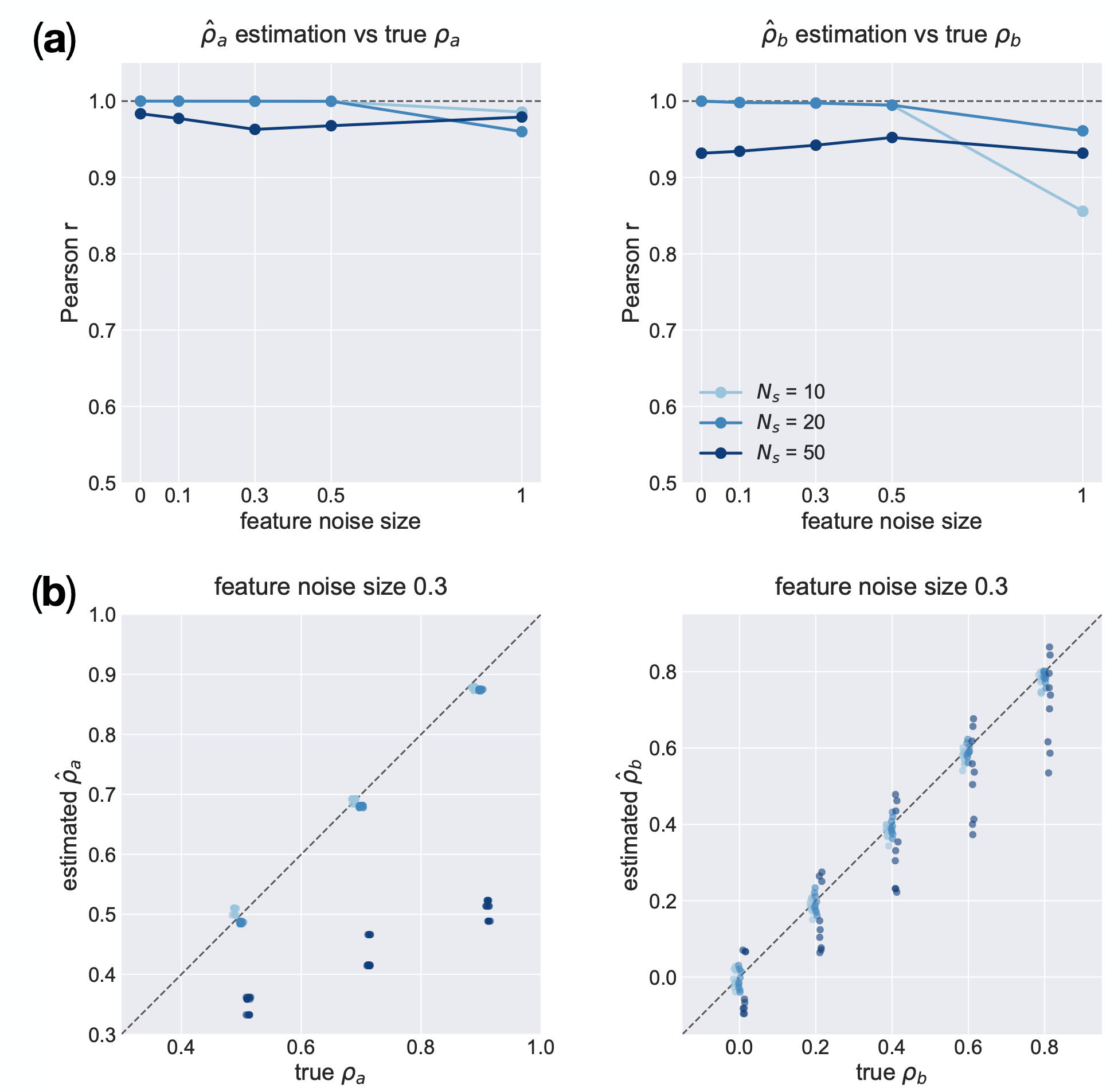}
    \caption{Task similarity estimation on simulated task pairs with CIFAR-100 dimensions, using fixed PCA rank $k=20$ and latent dimensions $N_s\in\{10,20,50\}$. 
    (\textbf{a}) Pearson correlations between estimated and true feature similarity (left) and readout similarity (right) across feature-noise levels. Each point summarizes 45 task pairs; dashed lines mark $r=1$. (\textbf{b}) Estimated versus true similarities at feature-noise level $0.3$. Each point represents one task pair, with colors indicating $N_s$ as in (a); dashed lines indicate exact agreement. Despite high correlations, feature similarity is systematically underestimated when the latent dimension exceeds the PCA rank ($N_s=50$, $k=20$).}
    \label{fig:estimation}
\end{figure}

We choose dimensions matching CIFAR-100: $\Nx=D=768$, $N=2500$ training samples per task, and $\Ny=5$ outputs. We vary $\Ns\in\{10,20,50\}$ around the fixed PCA rank $k=20$ used for CIFAR-100, and sweep $\rho_a\in\{0.5,0.7,0.9\}$ and $\rho_b\in\{0,0.2,0.4,0.6,0.8\}$ with three independent draws per combination. Fig.~\ref{fig:estimation}a shows that across the tested conditions, both estimators correlate strongly with the true similarities (Pearson $r\geq0.93$), except for $\hat\rho_b$ at $\Ns=10$ and noise level $1$, where $r=0.86$ (Fig.~\ref{fig:estimation}a). Fig.~\ref{fig:estimation}b plots individual estimates against the true parameters at noise level $0.3$. Feature-similarity estimates lie close to the identity line for $\Ns=10$ and $20$, but underestimate $\rho_a$ at $\Ns=50$, where the retained PCA rank is smaller than the true latent dimension.  Overall, the estimators track changes in task similarity well, although retaining fewer PCs than the true latent dimension can bias the estimated feature overlap.

\begin{figure}[h!]
    \centering
    \includegraphics[width=.4\textwidth]{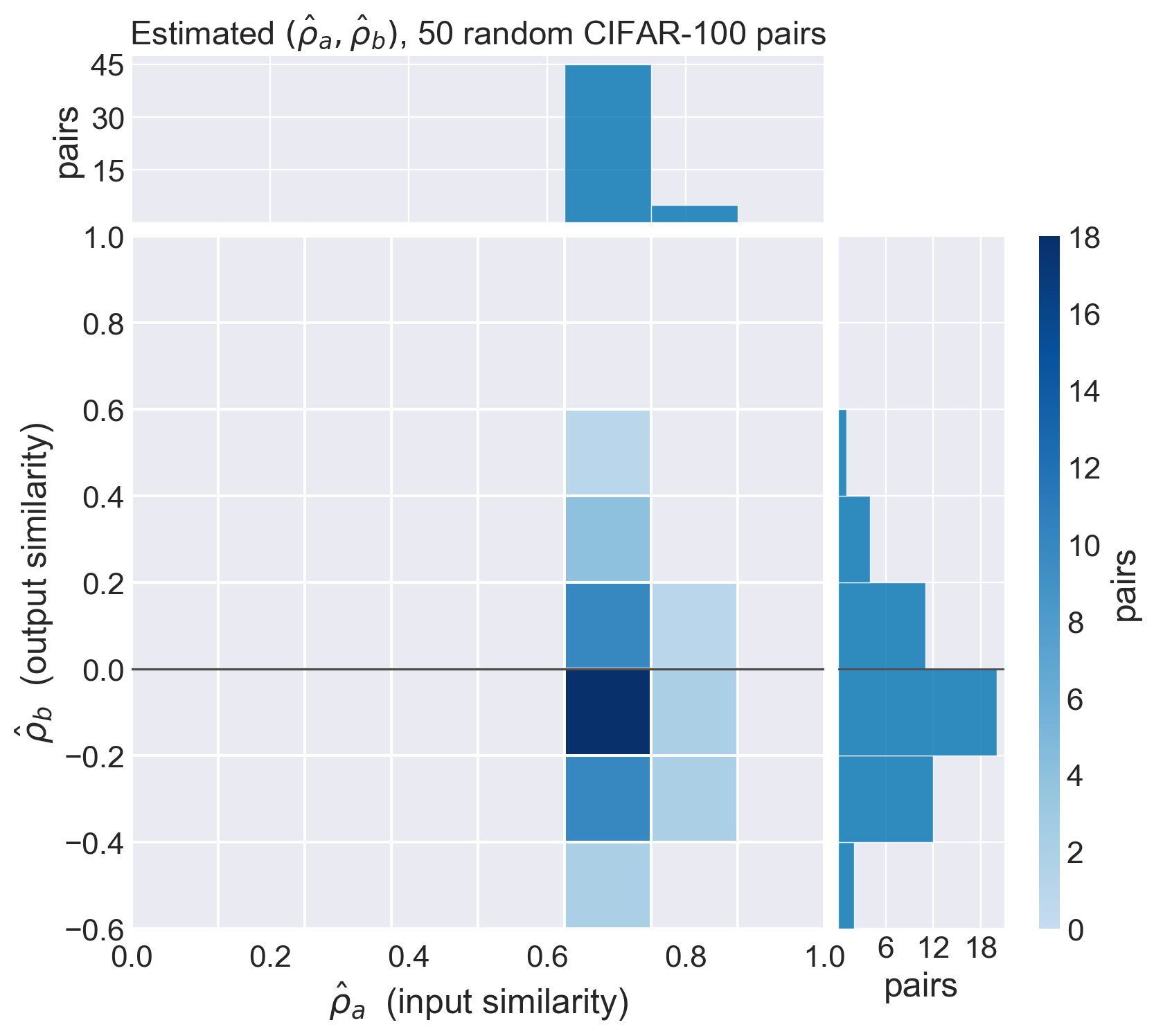}
    \caption{Estimated feature similarity $\hat\rho_a$ and readout similarity $\hat\rho_b$ for 50 randomly drawn CIFAR-100 task pairs. The heatmap shows the joint distribution, with color indicating the number of pairs per bin. The top and right histograms show the marginal distributions.}
    \label{fig:cifar-similarities}
\end{figure}

Fig.~\ref{fig:cifar-similarities} shows the estimated task similarities for 50 randomly drawn CIFAR-100 task pairs. Feature similarity is concentrated in a narrow interval, whereas readout similarity is distributed around zero. 

\subsection{Task fitting, reweighting, and selection}
\label{app:exp1-solve}

Let $X_\mu\in\R^{N_\mu\times D}$ contain the task-$\mu$ features as rows, and $Y_\mu\in\R^{N_\mu\times 5}$ the corresponding one-hot targets. The task-1 head is fit once per pair by ridge regression,
\begin{equation}
W_1^\top
=
\left(X_1^\top X_1+\lambda_\mathrm{fit} I\right)^{-1}X_1^\top Y_1,
\qquad
\lambda_\mathrm{fit}
=
10^{-3}\,\frac{\tr(X_1^\top X_1)}{D}.
\end{equation}
This is the empirical counterpart of the minimum-norm task-1 solution of Section~3, with a small ridge added only to condition the inverse.

The novelty and residual scores of Eq.~\eqref{eq:expscores} are then computed from $W_1$, and the task-1 PCA subspace on the full task-2 training set. For score-proportional reweighting, we normalize the scores to have mean 1,
\[
\tilde{\sigma}_i
=
\frac{\sigma_i}{N^{-1}\sum_j \sigma_j},
\]
and solve the finite-sample version of Eq.~\eqref{eq:weightedobj},
\begin{equation}
\left(X_2^\top \diag(\tilde{\sigma}) X_2+\lambda_{\mathrm{emp}} I\right)W_2^\top
=
X_2^\top \diag(\tilde{\sigma})Y_2+\lambda_{\mathrm{emp}} W_1^\top .
\label{eq:anchored}
\end{equation}
Uniform reweighting corresponds to $\tilde{\sigma}_i=1$ for all samples.
Here, $\lambda_{\mathrm{emp}}$ is the ridge coefficient for the sum of the weighted training losses, distinct from the normalized theoretical parameter $\lambda$.

For hard selection at budget $B\in\{70\%,50\%,30\%\}$, we retain the top $BN$ task-2 samples according to the same score and solve Eq.~\eqref{eq:anchored} on the retained subset with uniform weights. The budget-matched reference randomly selects the same number $BN$ of samples and applies the identical solve.

\textbf{Score normalization.}
Empirical feature norms vary across samples and can influence both novelty and residual scores. We divide both scores by $\|\phi(x)\|^2$ to reduce their sensitivity to input magnitude. For novelty, this gives the fraction of the squared feature norm lying outside the task-1 subspace; for residual scoring, it scales prediction error relative to the squared feature norm. We apply the same normalization before score-proportional reweighting and hard selection.

\subsection{Matched-error protocol}
\label{app:exp1-matched}

Because scoring changes both task-1 and task-2 performance, we compare methods at matched task-2 test error, following the definition of $G$ in Section~4. For each task pair and sampling rule, we first retain the monotone branch of the $\lambda_{\mathrm{emp}}$ sweep: scanning from large to small $\lambda_{\mathrm{emp}}$, we keep points that set a new minimum in $\epsilon_2$, excluding the small-$\lambda_{\mathrm{emp}}$ region where test error can increase again due to overfitting. We then restrict to the overlapping $\epsilon_2$ range of the scored and reference branches, interpolate the reference task-1 error at each scored value of $\epsilon_2$, and compute
\[
G_{\mathrm{rel}}
=
\frac{\epsilon_1^{\mathrm{ref}}-\epsilon_1^{\mathrm{score}}}
{\epsilon_1^{\mathrm{ref}}}.
\]
The reference is uniform weighting for reweighting, and a random subset of the same size for hard selection.  We report the relative retention gap $G_{\mathrm{rel}}$ in empirical experiments to account for differences in baseline task-1 error across task pairs, facilitating comparison of selection effects across tasks and datasets. To average across task pairs, each matched range is rescaled to its relative position along the reference trade-off curve, from the untouched $W_1$ to the best task-2 fit. 

For each pair, $G_{\mathrm{rel}}$ is averaged over the middle 40-85\% of the trade-off range. Near the task-2-optimal endpoint, the curves become nearly vertical and the matched overlap shrinks. We therefore truncate the upper edge to the last position at which all 50 task pairs contribute. This excluded region is shaded in the gap figures.

\subsection{Supplementary results}
\label{app:exp1-supp}

\begin{figure}[h!]
    \centering
    \includegraphics[width=\textwidth]{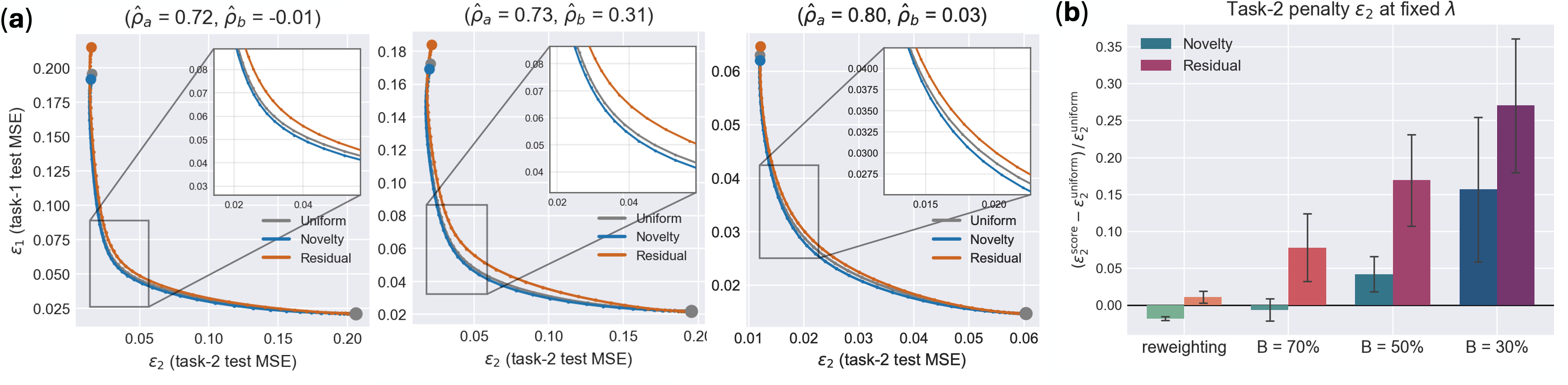}
    \caption{\textbf{CIFAR-100 main section supplementary results.}
    \textbf{(a)} Trade-off curves $\epsilon_1$ vs.\ $\epsilon_2$ for three more task pairs under uniform, novelty, and residual score-proportional reweighting, with each pair's estimated similarities above the panel. Insets magnify the bend of the trade-off, where novelty lies below uniform and residual above it, as predicted in the conflict regime. Circles mark the sweep endpoints, $W_1$ at large $\lambda_{\mathrm{emp}}$ (lower right) and the full task-2 fit at $\lambda_{\mathrm{emp}} \to 0$ (upper left).
    \textbf{(b)} Relative task-2 test-error penalty against uniform at the fixed reference scale (Appendix~\ref{app:exp1-supp}), for reweighting and hard selection at budgets $B \in \{70\%, 50\%, 30\%\}$. Error bars are 95\% CIs over the 50 task pairs. }
    \label{fig:exp1supp}
\end{figure}

Fig~\ref{fig:exp1supp}a shows trade-off curves for three more example task pairs in the same style as Fig.~\ref{fig:exp}a. 

\begin{figure}[h!]
    \centering
    \includegraphics[width=.6\textwidth]{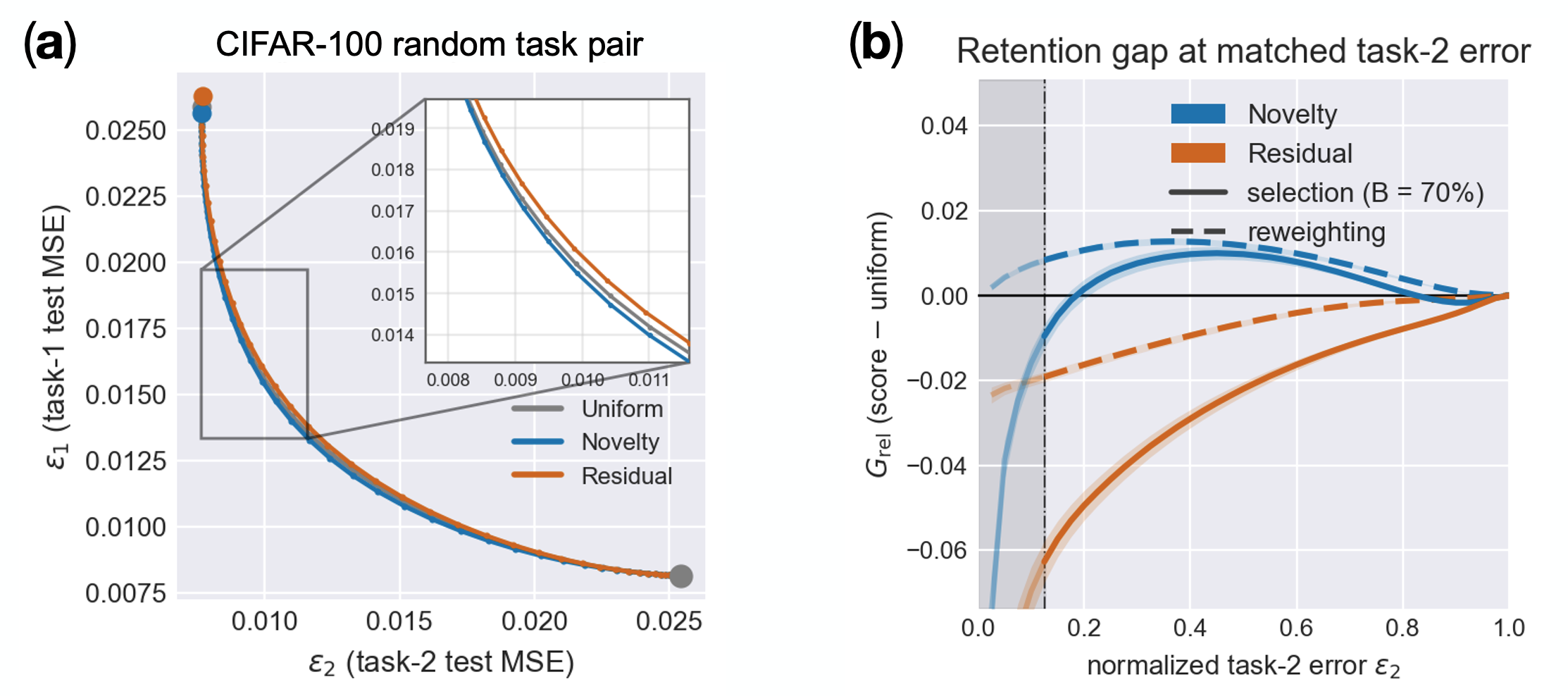}
    \caption{
    \textbf{Larger-output CIFAR-100 experiments.}
    Each task contains 50 classes with 100 images per class.
    \textbf{(a)} Task-1 versus task-2 test-error curves for one random task pair.
    The smaller separation under reweighting is consistent with residual scores becoming more uniform as output dimension increases.
    \textbf{(b)} Relative retention gaps at matched task-2 error under reweighting (dashed) and hard selection at $B=70\%$ (solid). Mean and 95\%CI obtained over 50 random task pairs.
    The qualitative pattern resembles the five-class setting: novelty improves retention over most of the matched range, while residual scoring increases forgetting. Hard selection strengthens the residual disadvantage.    }
    \label{fig:exp1supp2}
\end{figure}

Fig.~\ref{fig:exp1supp}b reports the task-2 error penalty for the fixed-$\lambda_{\mathrm{emp}}$ comparison shown in Fig.~\ref{fig:exp}c. At fixed $\lambda_{\mathrm{emp}} = 10^{-2}\,\frac{\tr(X_1^\top X_1)}{D}$ across budgets, novelty's mean relative reduction in task-1 error exceeds its mean relative increase in task-2 error.

We also repeat the CIFAR-100 experiment with 50 classes per task and 100 images per class (Fig. \ref{fig:exp1supp2}). The larger-output setting shows qualitatively similar behavior to the five-class experiment, that novelty generally improves retention at matched task-2 error, whereas residual scoring worsens it, although the gaps are smaller.

\subsection{Five-task CIFAR-100 at matched current-task loss}
\label{app:exp1-five-task}

We extend the linear CIFAR-100 experiment to five sequential tasks, using the same frozen features and shared five-output readout as in Appendix~\ref{app:exp1-mapping}. Each sequence starts with one of the 50 task pairs above and adds 3 more five-class tasks drawn without replacement from the remaining classes. We use the fitting and score-normalization procedures of Appendix~\ref{app:exp1-solve}. When learning task $\mu$, we penalize changes to the readout using $\lambda\|W-W_{\mu-1}\|_F^2$, where $W_{\mu-1}$ is that method's readout after task $\mu-1$. Residual scores are computed on the current task's training samples using this preceding readout. Novelty scores project out the span of the top-20 PCA directions from all earlier tasks, following the construction in Appendix~\ref{app:five-task}. We compare retention at matched current-task test loss. Within each trajectory, the regularization strength is held fixed across tasks 2–5. We sweep this strength for each scored method to match the uniform reference’s current-task loss separately at each stage. 

\begin{figure}[h!]
    \centering
    \includegraphics[width=.60\textwidth]{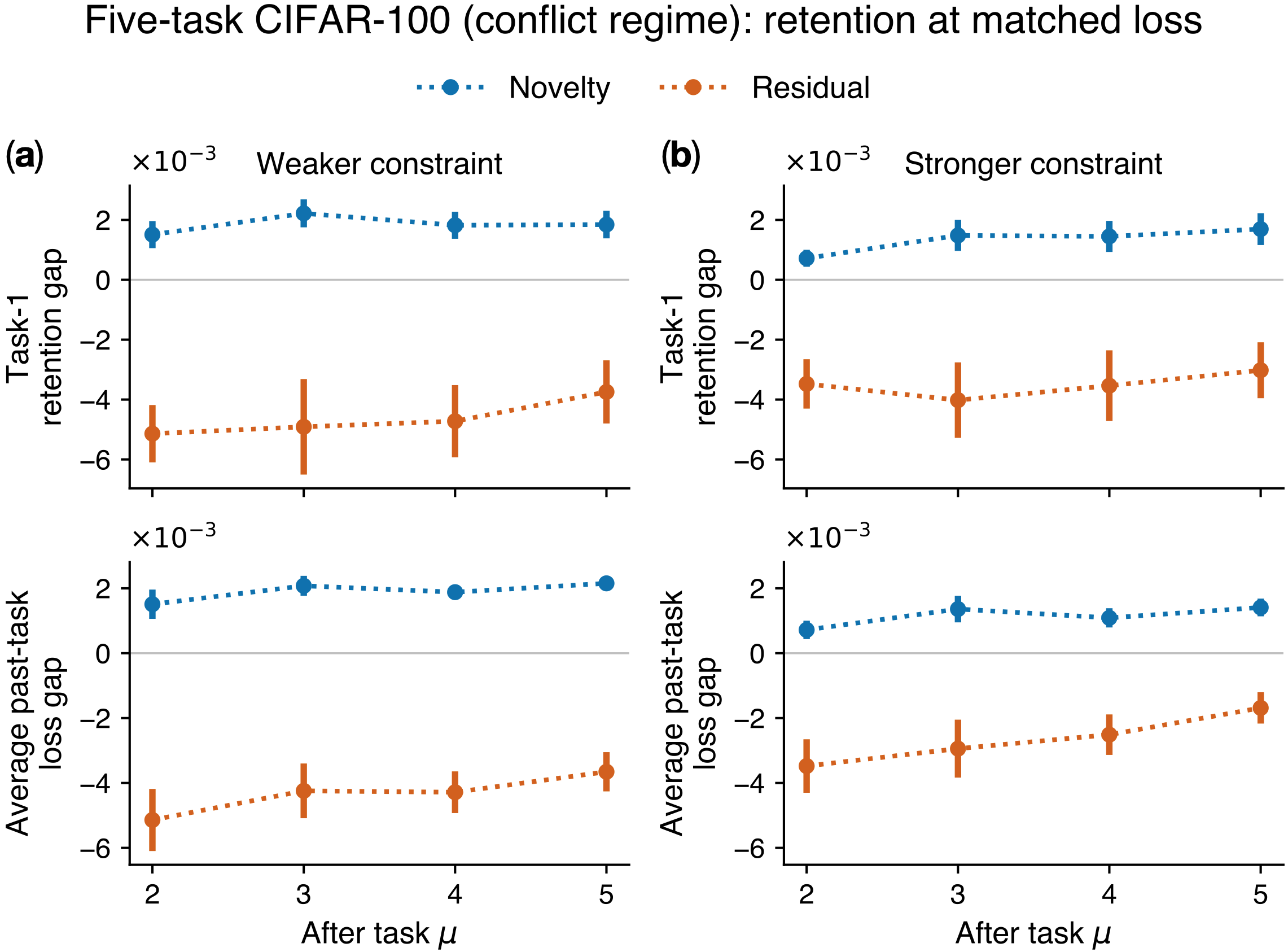}
    \caption{\textbf{Five-task linear CIFAR-100 retention at matched current-task loss.} The uniform reference uses \textbf{(a)} $\lambda_{\mathrm{unif}}=10\,\tr(X_1^\top X_1)/D$ (weaker constraint, left) and \textbf{(b)} $\lambda_{\mathrm{unif}}=50\,\tr(X_1^\top X_1)/D$ (stronger constraint, right). Top: task-1 test-loss gap. Bottom: average test-loss gap over all earlier tasks. Gaps are absolute loss differences, uniform minus scored reweighting. Points show mean paired gaps over 50 sequences; error bars are 95\% paired $t$-confidence intervals. }
    \label{fig:cifar-linear-seq}
\end{figure}

We use uniform-reference strengths $\lambda_{\mathrm{unif}}=10\,\tr(X_1^\top X_1)/D$ and $50\,\tr(X_1^\top X_1)/D$, where $X_1$ contains the full task-1 training features. Each strength is held fixed across tasks 2-5. These settings probe intermediate learning, where theory predicts larger retention gaps. After task-2, they achieve a median 82.6\% and 54.5\% of the available loss reduction along the uniform trade-off curve in Fig.~\ref{fig:exp}a, respectively. 

Fig.~\ref{fig:cifar-linear-seq} shows the same ordering as the conflict simulations of Appendix~\ref{app:five-task}: novelty improves both task-1 retention and average past-task retention relative to uniform reweighting, whereas residual reweighting worsens both. This ordering holds after each of tasks 2-5 under both regularization strengths.

\subsection{Nonlinear CIFAR-100 training}
\label{app:exp1-nonlinear}

Here, we test whether the predicted score ordering extends to nonlinear gradient-based training under fixed data budgets, a setting closer to practical data pruning.

\begin{figure}[h!]
    \centering
    \includegraphics[width=\textwidth]{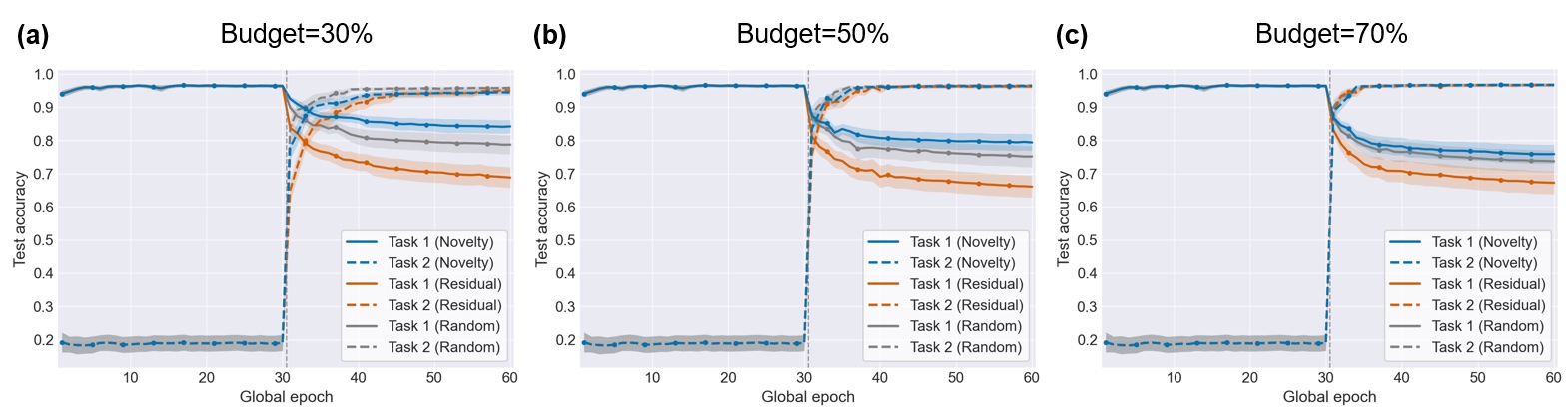}
    \caption{\textbf{Nonlinear CIFAR-100 results under task-2 data budgets $B\in\{70\%,50\%,30\%\}$.}
    Test accuracy against global training epoch for novelty, residual, and random task-2 selection. Shaded regions are the SEM over 30 test tasks. }
    \label{fig:cifar-mlp}
\end{figure}

The nonlinear experiment keeps the continual structure of the linear set-up in Section~\ref{sec:exp1} (two sequential five-class tasks with a single shared head) and replaces the anchored ridge solve by gradient training of a nonlinear classifier. Each image is embedded as the same ViT-B/16 feature, and the classifier consists of two dense MLP layers: a 256-dimensional hidden layer with ReLU followed by a 5-dimensional output passed through a softmax. The model is trained on the MSE loss with vanilla SGD without momentum, learning rate $0.1$ and batch size $16$. Each run consists of 30 training epochs on task-1 followed by 30 epochs on task-2. We evaluate this setup on 30 random task pairs. During task-2 training only a fixed budget fraction $B\in\{70\%,50\%,30\%\}$ of the task-2 training samples is used, selected by novelty score, residual score, or uniformly at random.

Figure~\ref{fig:cifar-mlp} reports test accuracy for both tasks as a function of the global epoch, task-1 training for epochs 1 to 30 and task-2 training for epochs 31 to 60. At every budget, novelty selection retains task-1 best, random selection is intermediate, and residual selection forgets most, the same ordering the theory predicts for the conflict regime, while all three rules reach comparable task-2 accuracy. The separation grows as the budget tightens and is largest at $B = 0.3$.

\subsection{End-to-end CIFAR-100 training}
\label{app:exp1-e2e}

The experiments above keep the feature representation fixed. Here, we test whether the score ordering persists when the feature extractor and readout are trained jointly. 

We use the task pairs, budgets, and selection rules of Appendix~\ref{app:exp1-nonlinear}, and replace the frozen features and MLP classifier by the ViT-B/16 backbone followed by a linear layer and a softmax, with all parameters trained in both tasks. We treat the backbone as the feature extractor and the linear layer as the readout, and examine their changes separately below. Each task pair starts from the pretrained backbone. The model is trained on the MSE loss using SGD with momentum $0.9$ and batch size $32$, with learning rate $10^{-3}$ for the backbone and $10^{-2}$ for the readout, for 5 epochs on task-1 followed by 15 epochs on task-2. The scores of Eq.~\eqref{eq:expscores} are computed once from the model obtained after task-1 training and are held fixed during task-2 training.

\begin{figure}[h!]
    \centering
    \includegraphics[width=\textwidth]{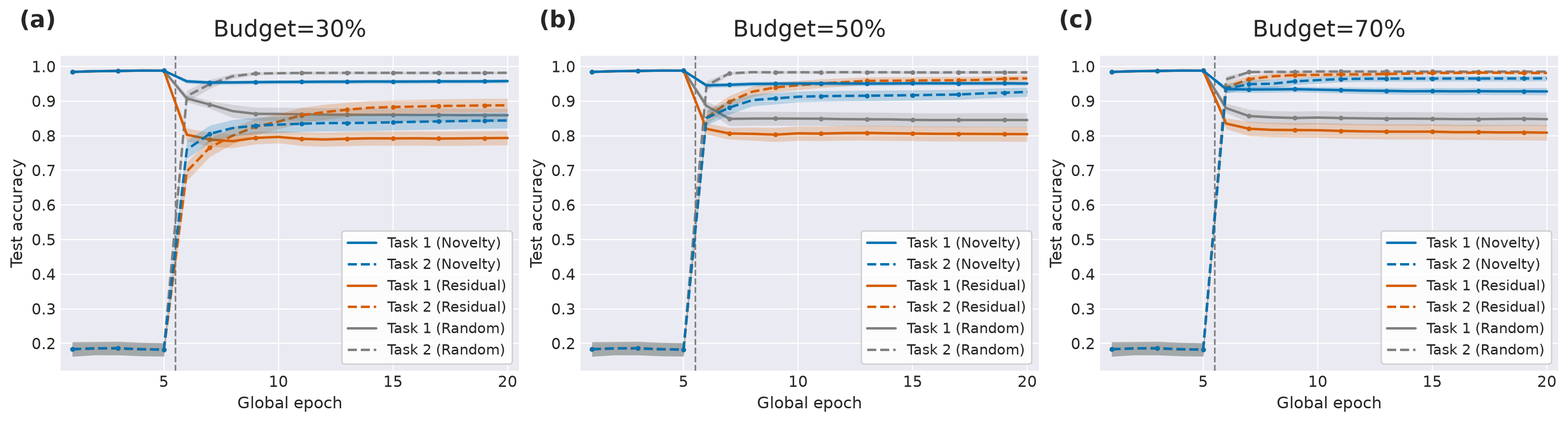}
    \caption{\textbf{End-to-end CIFAR-100 results under task-2 data budgets $B\in\{70\%,50\%,30\%\}$.}
    Test accuracy against global training epoch when the ViT-B/16 backbone is trained together with a linear head, for novelty, residual, and random task-2 selection. Task-1 is trained for epochs 1 to 5 and task-2 for epochs 6 to 20. Shaded regions are the SEM over 30 task pairs.}
    \label{fig:cifar-e2e}
\end{figure}

\paragraph{Results.} Fig.~\ref{fig:cifar-e2e} shows the same ordering observed with frozen features persists under end-to-end nonlinear training: at every budget, novelty selection retains task-1 best, random selection is intermediate, and residual selection forgets most. Novelty yields higher task-1 accuracy than random selection in all 30 task pairs at each budget. The three rules reach similar task-2 accuracy at $B=70\%$, whereas at $B=30\%$ novelty and residual selection learn task-2 less well than random selection, so the retention advantage of novelty at small budgets ($B= 30\%$) comes with lower task-2 accuracy.

We next examine what changes in the network during task-2 training at $B=30\%$; the other budgets yield the same qualitative results. Task-1 accuracy is $0.99$ before task-2 training and decreases to $0.96$, $0.86$, and $0.79$ after task-2 training under novelty, random, and residual selection, respectively. The backbone weights change little: the norm of the weight change is $(2\text{-}3)\times10^{-4}$ times the norm of the weights under all three rules. Nevertheless, both the representation and the readout change, with both changes following the same ordering as forgetting.

For the representation, we quantify the change as one minus the linear CKA~\citep{kornblith2019similarity} between the backbone output features of task-1 test images before and after task-2 training. This measure is $0.03$ for novelty, $0.05$ for random, and $0.07$ for residual selection. Across task pairs and selection rules, it correlates with the drop in task-1 accuracy (Spearman $\rho=0.80$).

For the readout, we hold the features obtained after task-2 training fixed and vary the linear layer applied to them. Applying the original task-1 readout to these features yields task-1 accuracies of $0.98$, $0.96$, and $0.93$ for novelty, random, and residual selection, respectively. This recovers part of the lost accuracy; the remaining drop reflects feature changes and is again smallest on average for novelty and largest for residual selection. Refitting a linear classifier on these features using the task-1 training set restores accuracy to $0.99$ under every rule, indicating that the representation changes while task-1 information remains linearly accessible. Together, our diagnostics show that selection affects forgetting through both the representation and the readout, with the same ordering of selection rules on average in both cases.

\paragraph{Extension to five sequential tasks.} We also extend the experiment from two tasks to sequences of five, as an end-to-end counterpart of the conflict sequences of Appendix~\ref{app:five-task}. Each sequence starts with one of the 30 task pairs above and adds three further five-class tasks drawn from the remaining classes, with the same shared readout, so that every pair of tasks is in the conflict regime. Task-1 is trained as before, and each selection rule than learns tasks 2 to 5 in turn, for 15 epochs each at $B=70\%$. Before each task, the scores are computed from the current model of that rule and are held fixed while the task is trained. The residual score uses the current model's prediction. For novelty, we store the top-$k$ principal directions ($k=50$) of the features of each task once it has been learned, and project out the span of the stored directions of all earlier tasks, in analogy to $P_{<\mu}$ in Appendix~\ref{app:five-task}.

\begin{figure}[ht!]
    \centering
    \includegraphics[width=.75\textwidth]{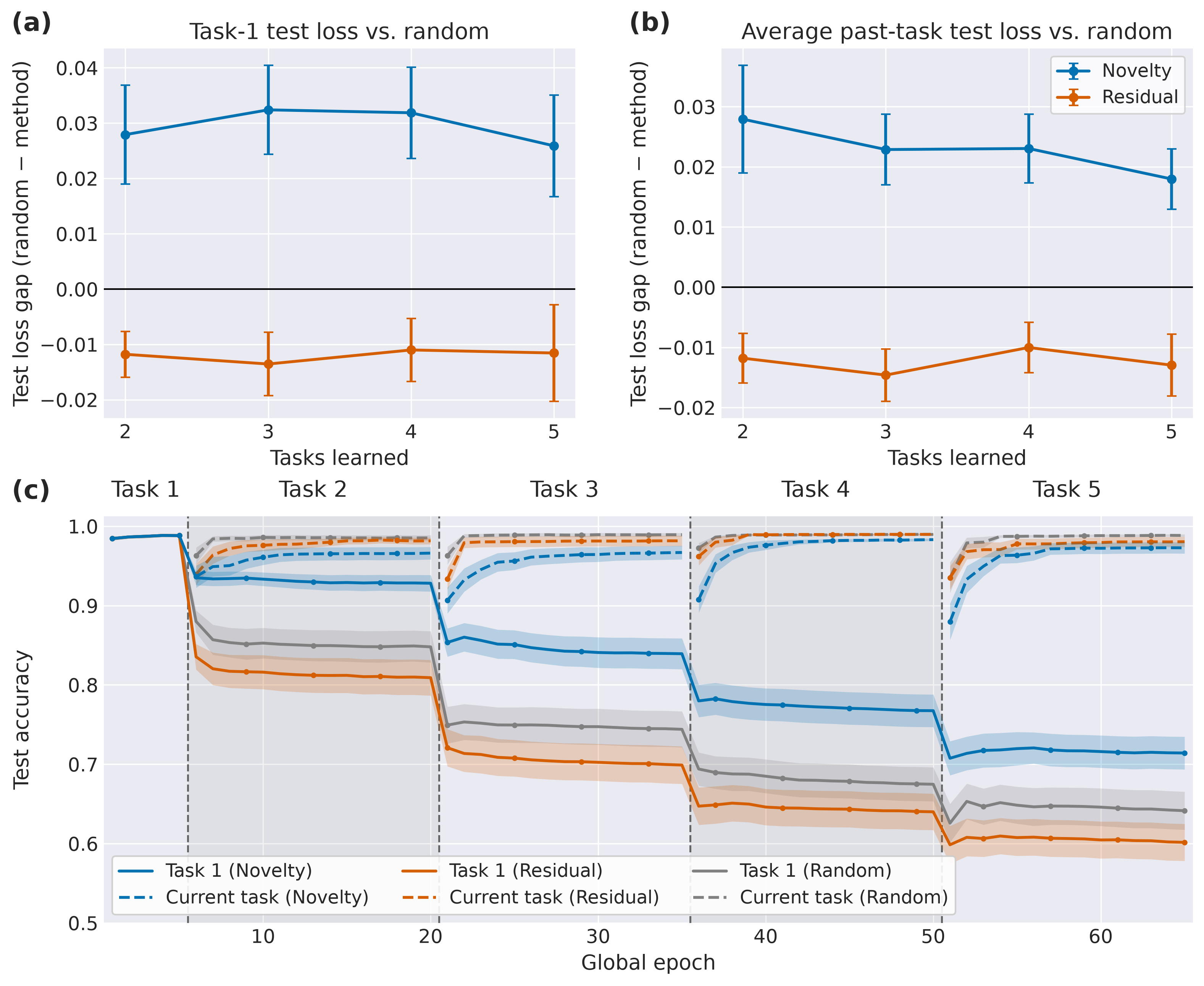}
    \caption{\textbf{End-to-end training over five sequential CIFAR-100 tasks at budget $B=70\%$.}
    \textbf{(a)} Task-1 test loss relative to random selection after each task has been learned, for novelty and residual selection.
    \textbf{(b)} The same for the average test loss over all earlier tasks. 
    In (a) and (b), the loss is the test MSE and gaps are random selection minus the selection rule on the same sequence, so positive values indicate better retention, as in Fig.~\ref{fig:five-task}; markers show means over 30 task sequences and error bars show 95\% confidence intervals.
    \textbf{(c)} Test accuracy against global training epoch. Solid lines show task-1 accuracy and dashed lines show accuracy on the task being trained; vertical dashed lines mark the task switches. Task-1 is trained for epochs 1 to 5 and each later task for 15 epochs. Shaded regions are the SEM over 30 task sequences.}
    \label{fig:cifar-e2e-seq}
\end{figure}

The ordering of the selection methods persists along the task sequence (Fig.~\ref{fig:cifar-e2e-seq}). 

As in Appendix~\ref{app:five-task}, we report the task-1 test loss and the average test loss over all earlier tasks. 
After each of tasks 2 to 5, novelty selection gives lower task-1 loss and lower average past-task loss than random selection, and residual selection gives higher values. 
After five tasks, task-1 test loss is $0.090$, $0.115$, and $0.127$ for novelty, random, and residual selection, and the corresponding task-1 accuracy is $0.71$, $0.64$, and $0.60$ (Fig.~\ref{fig:cifar-e2e-seq}c). 
Unlike the simulations of Appendix~\ref{app:five-task}, the rules are compared here at a fixed budget and number of epochs and not at matched current-task loss. Accuracy on the task being learned is between $0.97$ and $0.99$ for all rules at every stage, and is up to $0.02$ lower for novelty than for random selection.

These experiments show that the retention ordering predicted by the linear model can \emph{persist} during end-to-end fine-tuning of a pretrained network with evolving representations, although we have not examined training from scratch. A theoretical account of how representation learning interacts with sample selection and readout adaptation remains beyond the scope of this work.

\section{Experimental details: spanning the task-similarity plane (CUB-200 and AwA2)}
\label{app:exp2}

CUB-200 and AwA2 reuse the CIFAR-100 machinery, the anchored solve of Appendix~\ref{app:exp1-solve} and the matched-error protocol of Appendix~\ref{app:exp1-matched}. This section states the datasets, task constructions, and estimators, and the points where the protocol differs.

\subsection{Datasets, features, and projection}
\label{app:exp2-data}

CUB-200 contains 200 bird species, each annotated with class-level and  per-image visual attributes organized into semantic groups (back color, crown color, and so on). We use class-level continuous attribute vectors as regression targets, assigning the same target vector to all images of a class. AwA2 contains 50 animal classes, each annotated with a class-level vector of semantic attributes. Both annotations are continuous, rescaled to $[0,1]$, and used without binarization. CUB-200 uses its official train/test split. AwA2 only has a class-level zero-shot split, so we use a deterministic per-class 80/20 split. As on CIFAR-100, every head is fit on the training side and every reported error is held-out test MSE.

The backbone is a frozen ViT-S/16 ($D = 384$), from the same supervised ImageNet pretraining family as the ViT-B/16 used on CIFAR-100~\citep{dosovitskiy2020image, steiner2021train}. The smaller embedding is a practical necessity for CUB-200, where a task carries only around 300 training images, and is kept for AwA2 for consistency. For the same reason, a global PCA to 100 dimensions is applied before pair-level computation.

Both datasets use the similarity estimators presented in Appendix~\ref{app:exp1-mapping}. We use a task-subspace rank of $k=10$. Held-out attribute-regression performance plateaus at this rank: on AwA2 (eight attribute targets; task-1s of 100 experiment pairs, in each pair's 100-dimensional PCA space), $R^2$ is 0.896 at $k=10$, compared with 0.915 using the full 100-dimensional representation; on CUB-200 (ten-species tasks, eight attribute targets averaged over 15 attribute groups, in the 100-dimensional global PCA space), $R^2$ is 0.882 at $k=10$, compared with 0.883 using the full representation. Values are averaged over 100 task draws.

\subsection{Task construction}
\label{app:exp2-tasks}

For each task pair, we draw disjoint classes from the same dataset, and both tasks regress onto 8 continuous attribute targets through a shared linear head $W \in \R^{8 \times 100}$ on the projected features, the attribute-regression counterpart of the shared classification head on CIFAR-100. On CUB-200, tasks are random groups of 10 species. Each task reads out one semantic attribute group, keeping the top eight attributes from that group, and task-2's group differs from task-1's. Sampling from 100 species groups, 15 attribute groups, and 2 partner groups per condition gives 3000 conditions. The two attribute groups are different but often near-synonymous; for example, back and crown color share most of their selected attributes. Thus, CUB-200 readouts differ by body part while largely sharing the feature content on which the outputs rely.

On AwA2, tasks are disjoint class subsets. Because AwA2 classes have very unequal image counts, each task contains 3 to 10 classes so that every task has a comparable amount of training data, capped at 1500 images per task. Both tasks regress onto the same 8 attributes, fixed across all pairs and pre-selected for readout transferability, which allows natural task pairs to reach the agreement regime. We use two ways to broaden coverage across the similarity plane. First, taxonomic similarity between the two tasks' class subsets can raise $\hat\rho_a$ and $\hat\rho_b$ together. Second, we vary readout similarity by permuting task-2 target columns. Equal proportions of pairs receive no permutation or a permutation of 2, 4, 6, or 8 output dimensions (0\%, 25\%, 50\%, 75\%, or 100\% of the outputs). The permuted dimensions are chosen uniformly at random.  This leaves the features, and hence $\hat\rho_a$, unchanged while lowering $\hat\rho_b$, extending coverage away from the diagonal. In total, we generate and report 3000 pairs.

We fit $W_1$ and an independent task-2 head once on the training split, using ridge parameter $\lambda_{\mathrm{fit}}=10^{-2}\,\tr(X_1^\top X_1)/D$ and the procedure in Appendix~\ref{app:exp1-solve}. The independent task-2 head is used only to estimate $\hat\rho_b$. We compare score-proportional reweighting with uniform weighting on both datasets. Hard selection is evaluated on AwA2 at budgets $B\in\{30\%,50\%,70\%\}$ against random subsets of the same size. We omit hard-selection experiments on CUB-200 because of its small number of training samples per class. The task-2-loss-matched retention gap is computed over the middle 40-60\% of the trade-off, from $W_1$ toward the best task-2 fit. 

\subsection{Supplementary results}
\label{app:exp2-supp}

\begin{figure}[h!]
    \centering
    \includegraphics[width=.7\textwidth]{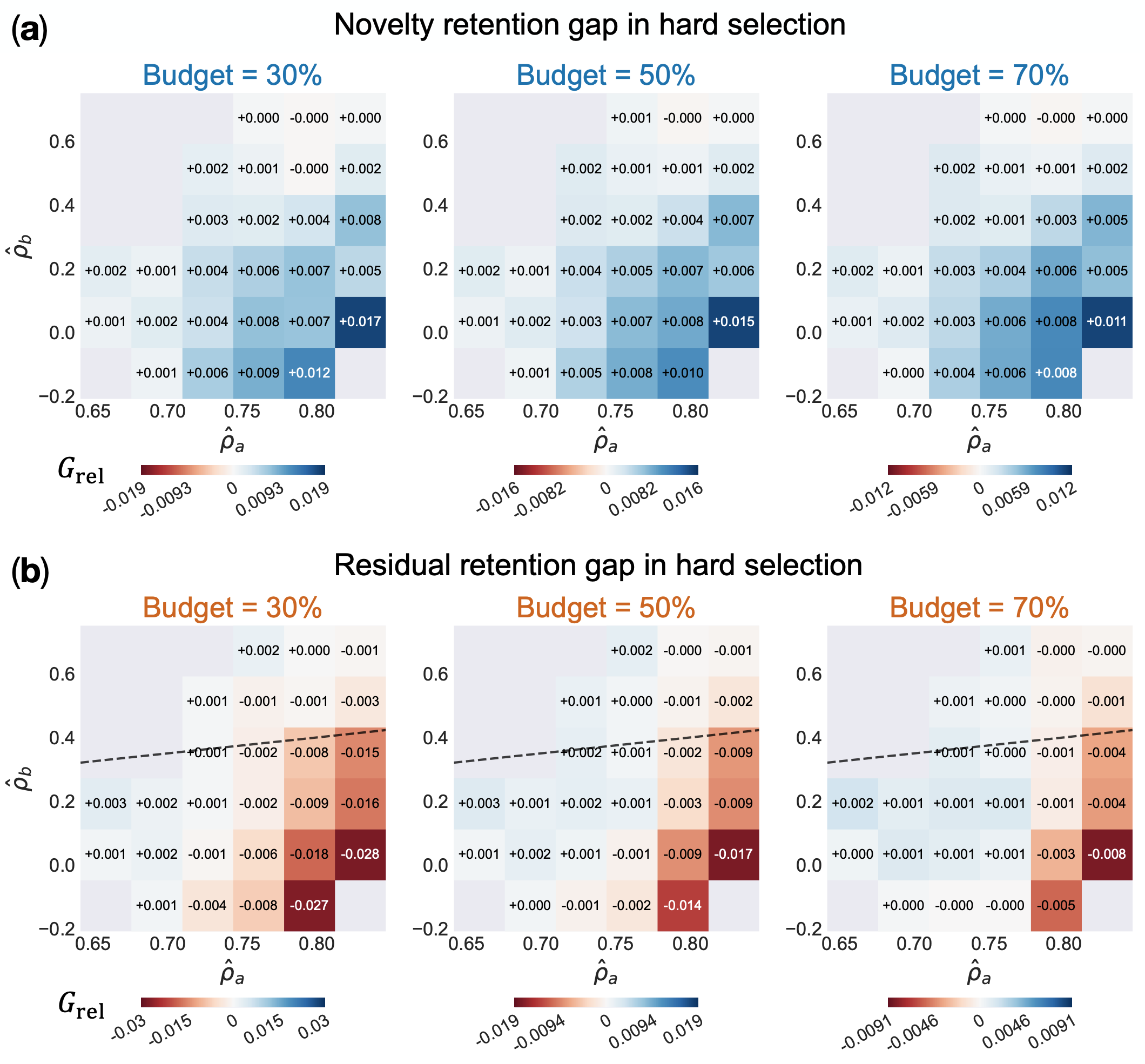}
    \caption{\textbf{Hard selection on AwA2 across selection budgets.}
    Matched-error retention gap $G_{\mathrm{rel}}$ relative to random subsets of the same size, binned on the estimated $(\hat\rho_a,\hat\rho_b)$ plane.
    \textbf{(a)} Novelty selection.
    \textbf{(b)} Residual selection.
    Columns show budgets $B=30\%,50\%,70\%$ from left to right. Positive values indicate better task-1 retention than the random reference. Cell values are averaged over task pairs within each bin; dashed lines mark the estimated theoretical boundary $\rho_b=\rho_a/2$. }
    \label{fig:exp2supp}
\end{figure}

Fig.~\ref{fig:exp2supp} reports AwA2 retention gap under hard selection at budgets $B\in\{30\%,50\%,70\%\}$. Novelty generally improves retention, whereas residual selection increases task-1 forgetting most strongly where feature overlap is high and readout similarity is low.

\begin{figure}[h!]
    \centering
    \includegraphics[width=.95\textwidth]{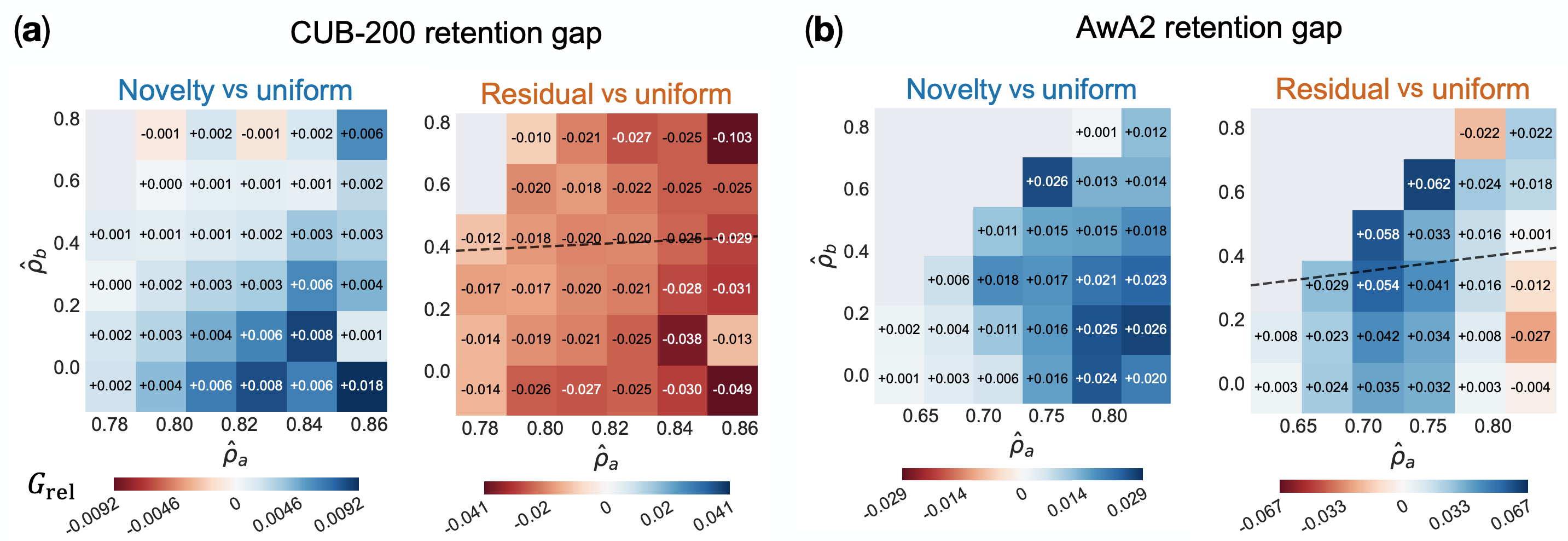}
    \caption{\textbf{Retention gaps with larger attribute output spaces.}
    Relative retention gap $G_{\mathrm{rel}}$ at matched task-2 test error under score-proportional reweighting, compared with uniform weighting.
    \textbf{(a)} CUB-200 with 15 outputs and 3000 task-pair conditions. 
    \textbf{(b)} AwA2 with 85 outputs and 5000 task-pair conditions. Cell values are averages within bins of estimated task similarity.  Dashed lines mark the estimated theoretical boundary $\hat{\rho}_b=\hat{\rho}_a/2$ for reference.
    }
    \label{fig:exp2supp2}
\end{figure}

\begin{figure}[h!]
    \centering
    \includegraphics[width=\textwidth]{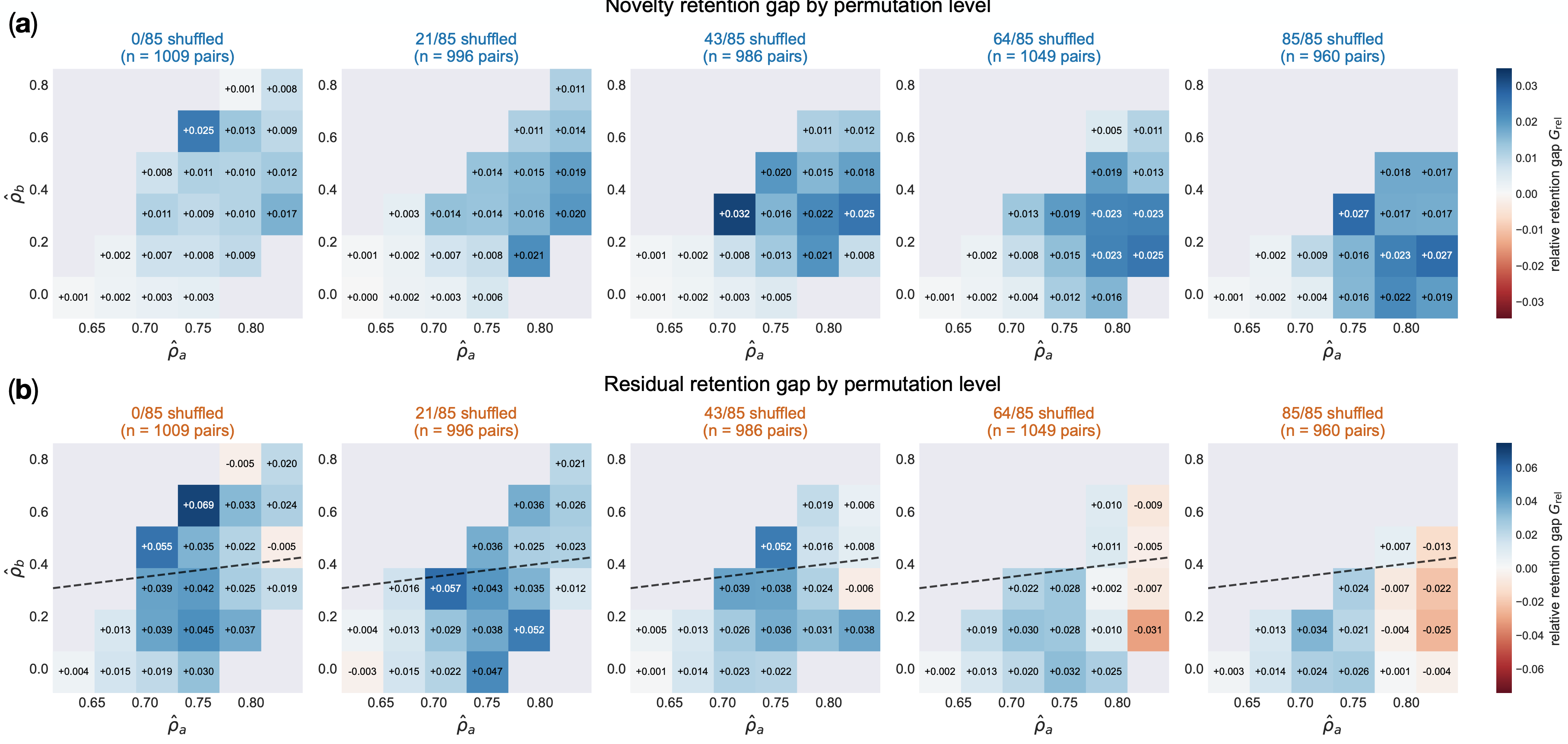}
    \caption{
    \textbf{AwA2 retention gaps by output-permutation level.}
    The 85-output experiment is partitioned by the number of task-2 output coordinates selected for permutation: 0, 21, 43, 64, and 85 (columns, left to right). Panel titles report the number of task pairs in each group.
    \textbf{(a)} Novelty reweighting yields overall positive mean retention gaps across the displayed bins at every permutation level.
    \textbf{(b)} Residual reweighting exhibits a stronger dependence on task relationships: negative gaps become more prominent under extensive output permutation, particularly at high feature similarity.
    Color scales are shared across columns within each row.
    Dashed lines mark $\hat{\rho}_b=\hat{\rho}_a/2$.
    }
    \label{fig:exp2supp3}
\end{figure}

We additionally evaluate larger output spaces using the full 15 attributes within an attribute group on CUB-200 and all 85 attributes on AwA2, with 3000 and 5000 task-pair conditions, respectively (Fig.\ref{fig:exp2supp2}, \ref{fig:exp2supp3}). Novelty generally improves retention, while residual reweighting increases forgetting across the sampled CUB-200 conditions and produces both benefits and harms on AwA2. Breaking down the AwA2 results by output-permutation level reveals that residual scoring increases forgetting more under more extensive remapping and strong feature overlap (Fig.\ref{fig:exp2supp3}). These observations support the qualitative dependence on task relationships.

\end{document}